\documentclass{apple/applemlr}
\usepackage{amsmath}
\usepackage{enumerate}
\usepackage{algorithm}
\usepackage{algpseudocode}
\usepackage{amsfonts}
\usepackage{amsthm}
\usepackage{diagbox}
\usepackage{colortbl}
\usepackage{amssymb}
\usepackage{xspace}
\usepackage{wrapfig}
\usepackage{adjustbox}
\usepackage{tabularx}
\usepackage{booktabs}
\usepackage{mathtools}
\usepackage{tikz}
\usepackage{enumitem}
\usepackage{silence}
\usepackage{dsfont}
\usepackage[table]{xcolor}
\usepackage[dvipsnames]{xcolor}
\usepackage{multirow}
\usepackage{makecell}
\usepackage{xfakebold}

\usepackage{amsmath,amsfonts,bm}

\def\eqref#1{equation~\ref{#1}}

\def\1{\bm{1}}

\def\vs{{\bm{s}}}

\DeclareMathAlphabet{\mathsfit}{\encodingdefault}{\sfdefault}{m}{sl}
\SetMathAlphabet{\mathsfit}{bold}{\encodingdefault}{\sfdefault}{bx}{n}

\newcommand{\z}{\mathbf{z}}

\newcommand{\cam}{{C}}
\newcommand{\bepsilon}{{\boldsymbol{\epsilon}}}

\newcommand{\E}{\mathbb{E}}

\newcommand{\KL}{D_{\mathrm{KL}}}

\usepackage{xspace}
\makeatletter
\DeclareRobustCommand\onedot{\futurelet\@let@token\@onedot}
\def\@onedot{\ifx\@let@token.\else.\null\fi\xspace}

\renewcommand{\emph}[1]{\textit{{#1}}}
 
\def\ie{\emph{i.e}\onedot} 
 
 \def\vs{\emph{vs}\onedot}

\makeatother

\definecolor{textgray}{HTML}{6E6E73}
\usetikzlibrary{positioning, calc}
\usetikzlibrary{decorations.pathmorphing}

\makeatletter
\patchcmd{\wrong@fontshape}{\@gobbletwo}{}{}{}
\makeatother
\numberwithin{equation}{section}
\makeatletter
\AtBeginDocument{
  \urlstyle{sf}
  
}
\makeatother

\definecolor{light}{RGB}{125, 125, 125}
\crefname{tcb@cnt@pbox}{code}{code}
\Crefname{tcb@cnt@pbox}{Code}{Code}
\crefname{assumption}{assumption}{assumption}
\Crefname{assumption}{Assumption}{Assumptions}

\newtcolorbox[auto counter]{pbox}[2][]{
  colback=white,
  title=Code~\thetcbcounter: #2,
  #1,fonttitle=\sffamily,
  fontupper=\sffamily,
  arc=2pt,
  colframe=bgcolor,
  coltitle=fgcolor,
  colbacktitle=bgcolor,
  toptitle=0.25cm,
  bottomtitle=0.125cm
}

\makeatletter
\newcommand\applefootnote[1]{%
  \begingroup
  \renewcommand\thefootnote{}%
  \renewcommand\@makefntext[1]{\noindent##1}%
  \footnote{#1}%
  \addtocounter{footnote}{-1}%
  \endgroup
}
\makeatother

\definecolor{cverbbg}{gray}{0.90}

\usepackage{times}
\usepackage{hyperref}
\usepackage{url}
\usepackage{xcolor}
\usepackage{graphicx}

\usepackage{booktabs}
\usepackage{multirow}
\usepackage{physics}
\usepackage{verbatim} 
\usepackage{enumitem}
\usepackage[table]{xcolor}
\usepackage{adjustbox}
\usepackage{makecell}
\usepackage{multirow}

\definecolor{linkblue}{RGB}{10, 59, 171}
\hypersetup{
    colorlinks=true,
    linkcolor=linkblue,
    citecolor=linkblue,
    urlcolor=linkblue,
}

\newcommand{\flito}[1]{{Flito}}

\newcommand{\blue}[1]{\textcolor{blue}{{#1}}}

\definecolor{tabfirst}{rgb}{1, 0.7, 0.7}
\definecolor{tabsecond}{rgb}{1, 0.85, 0.7}
\definecolor{tabthird}{rgb}{1, 1, 0.7}

\let\cite\citep

\title{FLiTo: Fast High-Fidelity 3D Generation via Image Supervision}

\author[*]{Dorian Chan$^1$}
\author[*]{Niki Nezakati$^{1,2}$}
\author{Muhammed Kocabas$^1$}
\author{Vishwanath Saragadam$^{2}$}
\author{Oncel Tuzel$^1$}
\author[*]{Jen-Hao Rick Chang$^1$}

\affiliation{\textsuperscript{1}Apple \quad \textsuperscript{2}University of California, Riverside}

\abstract{Recent advances in latent 3D generative modeling have enabled high-quality 3D content generation from images.
However, state-of-the-art models typically require many generation steps, resulting in substantial inference cost and limiting their use in interactive applications.
While distillation can reduce the number of sampling steps, generation quality degrades significantly in the few-step regime, particularly for single-step generation. 
In this work, we study how 2D supervision can be effectively incorporated to improve single- and few-step latent 3D generation.
We derive a variational objective that naturally unifies conditioning-image reconstruction with distribution matching against a teacher 3D generator.
Building on this formulation, we incorporate complementary forms of 2D supervision, including feature-distribution matching, semantic consistency, and human preference.
Through extensive ablations, we analyze the contribution of each supervision signal and show that 2D supervision is particularly effective in the challenging single-step regime.
Our final single-step generator achieves state-of-the-art speed and generation quality among single-step 3D generators, reducing FID by 47\% over the strongest baseline while running in 67.5 ms on an NVIDIA B200 GPU and 2.4 seconds on a MacBook Pro with M5 Max.}

\metadata[Code]{\url{{https://github.com/apple-aiml-research/ml-flito}}}
\metadata[Contributions]{$^*$ denotes equal contribution; work done while Niki Nezakati interned at Apple}
\date{\sffamily\today}

\begin{document}

\maketitle

\begin{figure}[h]
  \centering
  \includegraphics[width=\linewidth]{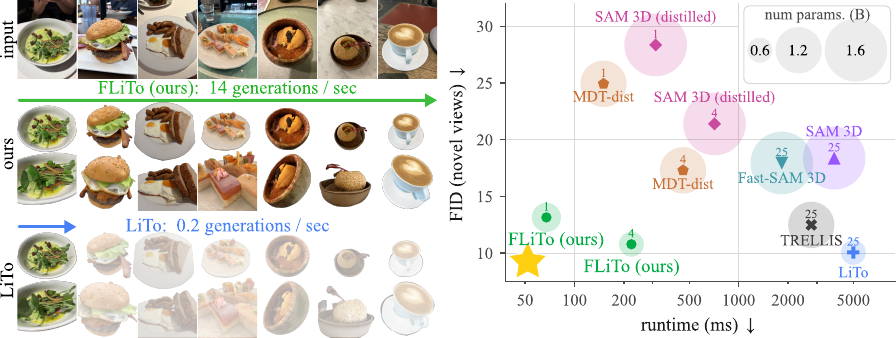}
  \caption{
  \textbf{FLiTo generates 70 3D latents in the time LiTo generates one.} Left: Our single-step model achieves $70\times$ speedup while closely matching the quality of the original multi-step LiTo model~\cite{chang2026lito}. Right: Across recent image-to-3D methods, FLiTo achieves a substantially better speed–quality trade-off. Marker size denotes model parameter count, and numbers indicate generation steps.
  Input photos are from authors' photo library. \blue{Please see the website for videos of generated objects.} }
  \label{figure: teaser}
\end{figure}

\section{Introduction}
\label{sec: intro}

Recent advances in image-to-3D generation have led to remarkable improvements in the quality and generality of generated 3D assets, as demonstrated by methods such as TRELLIS~\cite{xiang2025structured}, TRELLIS.2~\cite{xiang2025trellis2}, SAM3D~\cite{chen2026sam}, and LiTo~\cite{chang2026lito}.
However, high-quality generation typically relies on iterative sampling over many steps, resulting in substantial inference latency. 
Reducing this latency is important for bringing image-to-3D generation into interactive creative workflows, where users often need to quickly generate, inspect, and iterate on 3D assets.
Although recent works have explored distilling these multi-step models to fewer sampling steps, aggressive acceleration often comes at the cost of generation quality, and producing high-quality 3D assets in just a single step remains particularly challenging. 

This quality–efficiency trade-off becomes particularly pronounced as the number of sampling steps is reduced. 
Existing acceleration like Fast-SAM3D~\cite{feng2026fast} and distillation methods like SAM3D-distilled~\cite{chen2026sam} and MDT-dist~\cite{zhou2026few} can retain much of the quality of the original models (SAM3D and TRELLIS~\cite{xiang2025structured}) with a moderate number of steps, but their performance degrades rapidly under more aggressive reduction. 
As shown in \cref{figure: teaser}, the gap is especially large in the single-step setting, where the model must map an input image to a high-quality 3D representation in a single forward pass. 
This raises a natural question: how can we provide sufficiently strong supervision to a single-step model to recover the quality of iterative generation?

In this work, we show that meaningful 2D supervision can substantially narrow the quality gap between single-step and iterative image-to-3D generation. 
We begin by deriving a variational objective for maximizing the likelihood of 2D renderings of generated objects. 
This derivation naturally yields two complementary terms: a rendering objective that encourages consistency with the input image, and a Kullback–Leibler divergence (KL) regularizer that keeps the student distribution close to the teacher, which we instantiate using DMD~\cite{yin2311one}.
Our ablation shows that both terms are essential in practice.
Rendering supervision alone substantially improves the generation quality, but it leads to degenerate solutions that prioritize reconstructing the visible surface of the input view. 
The KL regularization prevents this collapse and restores complete, plausible 3D geometry and view-dependent appearance, validating the behavior predicted by our derivation.
Building on this perspective, we further interpret our framework as reward maximization with image-space rewards and a KL prior, allowing us to incorporate richer forms of 2D supervision, including semantic similarity~\cite{radford2021learning, tschannen2025siglip}, feature distribution matching~\cite{yang2026representation}, and human preference~\cite{ma2025hpsv3}.
Together, these ingredients produce our highest-quality single-step model, achieving the best FID among the compared single- and few-step methods while requiring only 67.5 ms on a B200 GPU, 92.2 ms on an H100 GPU, and 2.4 seconds on a MacBook Pro with M5 Max, from image to 3D latents.  
The same framework also generalizes to few-step generation, where it further improves the quality of a four-step model.

In summary, we make the following contributions: 
\begin{itemize}[leftmargin=*]
\item \textbf{Principled objective.} We derive a variational objective for maximizing the likelihood of 2D renderings and show that it naturally decomposes into a rendering objective and a KL regularizer.
\item \textbf{General 2D-supervision framework and detailed ablations.} We formulate our approach as reward optimization with a KL prior, enabling the incorporation of additional 2D supervision, including CLIP, SigLIP, feature-distribution matching, and human-preference objectives. Through detailed ablations, we demonstrate the complementary roles of the rendering and KL terms and quantify the contribution of each form of supervision.
\item \textbf{Strong empirical results.} Our method reduces FID compared with previous state-of-the-art single-step image-to-3D models, MDT-dist by 47\% and SAM3D-distilled by 53\%, while enabling highly efficient generation in only 67.5 ms on a B200 GPU and 2.4 seconds on a MacBook Pro. 
\end{itemize}

\section{Related Work}

\paragraph{3D generative modeling.}

3D-native generative modeling has been explored across a wide range of representations, including implicit fields, point-based representations, and learned latent spaces. 
Today, state-of-the-art approaches rely on latent representations that can be broadly classified into two categories. First, latent set approaches~\cite{zhang20233dshape2vecset,chang2026lito,zhang2024clay,zhao2025hunyuan3d,malik2026velox,chan2026splitandscale} effectively compress 3D objects into a latent point cloud, enabling a highly detailed latent representation that can pose difficulty for learning~\cite{lai2025lattice}. Second, sparse voxel representations~\cite{xiang2025structured,xiang2025trellis2,li2025sparc3d,chen2026sam,wu2024direct3d,wu2025direct3d} express objects as a combination of coarse voxel geometry and sparse latent appearance/geometric detail; however, such a decomposition necessitates two-stage generation.
Regardless the underlying representation, the vast majority of such approaches currently rely on flow-based multi-step models for generation, which are currently too costly for on-device usage. Our work explores how a LiTo flow-matching model~\cite{chang2026lito} can be accelerated to a few or even just a single step, while preserving much of the original performance via 2D image supervision.

\paragraph{Few-step generative modeling.}

Reducing the sampling cost of flow-based models has received considerable attention in image generation. 
Consistency Models \citep{song2023consistency} learn mappings from noisy diffusion trajectory points to their clean trajectory endpoints, enabling few-step sampling. 
MeanFlow \citep{geng2026mean} directly learns an average velocity field for few-step generation. 
Distribution Matching Distillation (DMD) \citep{yin2311one,yin2024improved} distills a diffusion model into a few-step generator by matching the generator and teacher distributions via an auxiliary flow model.
\citet{jiang2026dmdr} explored how DMD could be used as a KL formulation in a reinforcement learning framework for few-step models.
Our work leverages a similar formulation for 3D. 

Few-step generation has only recently been explored for 3D. 
SAM3D~\cite{chen2026sam} trained a shortcut model~\cite{frans2025one} for their sparse-structure generator, that enables higher quality with fewer sampling steps.
FlashVDM \citep{lai2025unleashing} introduced progressive flow distillation to reduce VecSet diffusion models to a few sampling steps, while MDT-dist \citep{zhou2026few} distilled TRELLIS~\cite{xiang2025structured} to one or two steps via a combined MeanFlow and DMD-style formulation. 
Rather than distilling the model, Fast-SAM3D \citep{feng2026fast} accelerated the pretrained SAM3D model \citep{chen2026sam} without retraining by reusing computation across sampling steps and tokens. 
Our work studies how supervision on the rendered 2D images can provide complementary training signals for few-step 3D generation.

\paragraph{2D supervision for 3D generation.}

We are not the first to explore how to train 3D generative models with 2D supervision. 
A significant body of work has explored how GAN-type architectures can be applied to this context, where a generator outputs a 3D representation while a discriminator provides feedback by comparing 2D renderings with ground truth images~\citep{chan2022efficient,skorokhodov20233d,chen2019learning,gao2022get3d}. 
However, such architectures are historically difficult to train and prone to mode collapse. 
Beyond adversarial supervision, pretrained 2D diffusion models have also been used for 3D generation through score-distillation sampling (SDS)~\citep{poole2022dreamfusion,wang2023prolificdreamer}, but these methods usually require per-sample optimization during inference. 
Alternatively, some approaches have explored directly reconstructing 3D representations from 2D diffusion model outputs, but the slight view inconsistency must be properly handled and can cause artifacts~\cite{tang2024lgm,bahmani2026lyra,han2024flex3d,li2024instant3d,xu2024instantmesh,xu2024grm}.
A number of approaches have also explored whether a 3D representation can instead be used as a bottleneck for 2D flow-based models~\citep{anciukevivcius2023renderdiffusion,cai2025baking}, but such techniques can be expensive as object coverage scales with the number of generated views.
Perhaps most relevant to our work, a few approaches have proposed integrating image-level losses on the denoised clean predictions during standard 3D flow matching training~\citep{shabanov2026free,peng2025lesson,liu2026nabla}; however, such techniques may break the diffusion trajectory, and are not directly applicable to few-step models. 
\citet{liu2026nabla} adapted such a framework with human preference and geometry rewards, at the cost of degraded FID and input text fidelity.
Some works have also integrated reward-based formulations into SDS~\cite{ye2024dreamreward,liu2025dreamreward,zhou2502dreamdpo}, but still require slow optimization-based generation.
In the space of 3D reconstruction, a few works have adopted semantic consistency losses that are similar to ours to supervise novel views~\cite{reddy2024g3dr,jiang2024real3d}, but they usually produce blurry novel views thanks to their regression formulation.

\section{Method}
\label{sec: method} 

\begin{figure}[t]
    \centering
    \includegraphics[width=\linewidth]{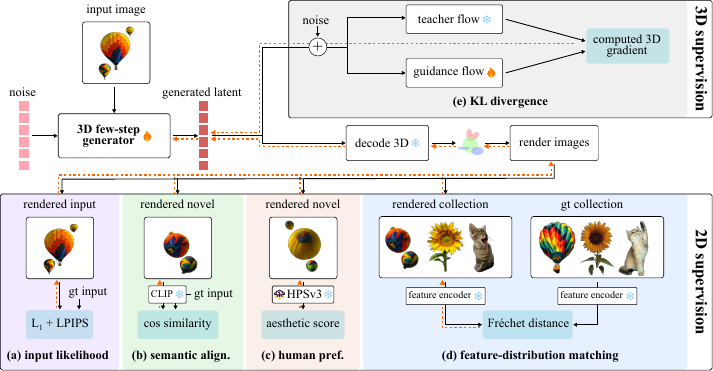}
    \caption{
    \textbf{Overview of our framework.} We propose 2D image supervision for improving the quality of a few-step image-to-3D generator. We increase the likelihood of the input image via a reconstruction loss \textbf{(a)}, align the semantics of novel views and the input view via CLIP~\cite{radford2021learning} similarity \textbf{(b)}, maximize human preference score~\cite{ma2025hpsv3} \textbf{(c)}, and align the overall rendered image distributions via Fr\'echet distance~\cite{yang2026representation} \textbf{(d)}. Simultaneously, to avoid significantly diverging from 3D priors, we maintain a KL-divergence term via DMD~\cite{yin2311one} with a multi-step 3D teacher flow model \textbf{(e)}. Image credits: \cite{hotairballoon,hotairballoons,sunflower_3,sunflower_2,cat_1,cat_2}.
    }
    \label{fig:overview}
\end{figure}

\begin{figure}[t]
    \centering
    \includegraphics[width=\linewidth]{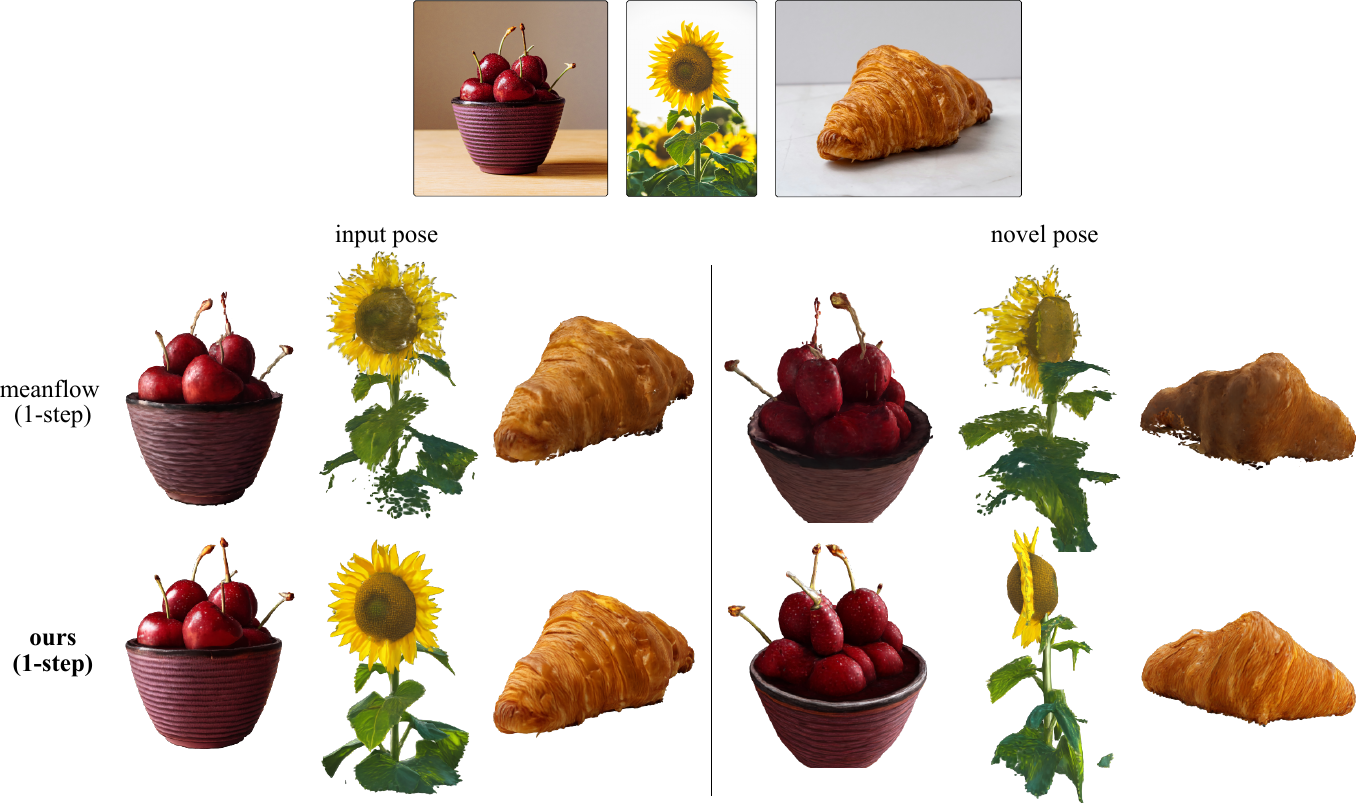}
    \caption{
    \textbf{Qualitative comparison of 1-step meanflow versus our image-supervised recipe}. By training with 2D rewards combined with a latent KL divergence term, degenerate geometry and fine details are significantly improved relative to a MeanFlow base model~\cite{geng2026mean}. Image credits: \cite{cherries,sunflower_1,croissant}.
    }
    \label{fig:qualitative_meanflow_comp}
\end{figure}

As discussed in \cref{sec: intro}, the performance of 3D generative models degrades as the number of sampling steps decreases, particularly for the single-step setting.
We attribute this to the reduced capacity of the generative process --- as step count decreases, the model has fewer opportunities to refine its own output, and must instead commit to a final 3D asset in one pass.
To address this problem, we note that generated objects are ultimately perceived through their rendered 2D views.
We therefore hypothesize that, when the capacity of the generative process is severely constrained, as in one-step generation, directly supervising these renderings provides a stronger and more effective learning signal than relying on 3D supervision alone.
This motivates our use of 2D image supervision to improve the quality of aggressively distilled 3D generators.
See \cref{fig:overview} for illustration.

\subsection{Maximizing 2D image likelihood via variational lower bound}

Given a dataset $\mathcal{D} = \left\{ (I_1, I'_1, \cam'_1), \dots, (I_n, I'_n, \cam'_n) \right\}$, where $I_j$ is the input image that defines the world coordinate, $I'_j$ is the image when viewing the scene from camera $\cam'_j$, we maximize the log-likelihood of the rendered $I'$ from camera $\cam'$: 
\begin{align}
\log p(I' \mid I, \cam') = \log \int p(I', \z \mid I, \cam') \dd{\z}  
= \log \int p(I' \mid \z, \cam') \, p(\z \mid I) \dd{\z} \nonumber \\ 
\ge \int q_\theta(\z \mid I) \, \log p(I' \mid \z, \cam') \dd{\z} - \KL\left(q_\theta(\z \mid I) \parallel p(\z \mid I) \right), \label{eq: image elbo}
\end{align}
where $p(\z \mid I)$ is the prior distribution of the 3D latent given the input image, implemented via a teacher image-to-3D generator, $q_\theta(\z \mid I)$ is the image-to-3D generator we are training, $p(I \mid \z, \cam) = \mathcal{N}(I ; f(\z, \cam), \sigma^2)$ models the distribution of the rendered image given 3D and camera, and $f(\z, \cam)$ is the deterministic process of decoding the 3D latent $\z$ into 3DGS and render from the camera $\cam$.
Intuitively, the first term in \cref{eq: image elbo} enables us to optimize the image-to-3D model $q_\theta$ by comparing rendered images while the KL divergence term makes sure $q_\theta$ generates meaningful 3D latents instead of creating 2D billboards. 

We intentionally choose $q_\theta(\z \mid I)$ (instead of $q_\theta(\z \mid I, I', \cam')$), which enables us to optimize the single image-to-3D model $q_\theta$. 
However, as $q_\theta$ is unaware of $I'$ and $\cam'$, there can be multiple possibilities for $I'$ when $\cam'$ sees unobserved regions in the input image $I$.
This makes $p(I' \mid \z, \cam')$ low and the lower-bound loose. 
An ideal generated 3D object only guarantees the rendered input view should look like the input image (\ie, the input image has high likelihood when evaluating $p(I' \mid \z, \cam')$). 
Thus, we use the input camera as $\cam'$. 
This ensures the generated object $\z$ looks like the input image $I$ when rendered from the input viewpoint. 
In practice, instead of using the $\ell_2$ loss (which assumes $p(I \mid \z, \cam)$ is a Normal distribution), 
which tends to cause blurry images, we use a combination of $\ell_1$ and LPIPS losses~\cite{zhang2018unreasonable, johnson2016perceptual}. 
Specifically, let $I_0$ and $A_0$ be the RGB image and alpha mask of the input conditioning view, and $\hat{I}_0$ and $\hat{A}_0$ be the corresponding renderings of the generated object. We have
\begin{align}
\mathcal{L}_{\mathrm{rec}}
= 
\frac{1}{hw}\, \|I_0-\hat{I}_0\|_1
+
\lambda_{\mathrm{lpips}}
\operatorname{LPIPS}(I_0,\hat{I}_0) 
+
\frac{1}{hw} \, \|A_0-\hat{A}_0\|_1
+
\lambda_{\mathrm{lpips}}
\operatorname{LPIPS}(A_0,\hat{A}_0),
\end{align}
where we set $\lambda_{\mathrm{lpips}}=0.2$. 

The KL divergence $\KL\left(q_\theta(\z \mid I) \parallel p(\z \mid I) \right)$ is difficult to compute in general; but in our case $q_\theta(\z \mid I)$ is a deterministic function, $G_\theta(\bepsilon)$, that push-forwards an initial noise $\bepsilon$, we can compute its gradient following~\citet{yin2311one} and \citet{wang2023prolificdreamer}: 
\begin{align}
\grad_\theta \, \KL\left(q_\theta(\z \mid I) \parallel p(\z \mid I) \right) = - \underset{\substack{\bepsilon \sim \mathcal{N(\mathbf{0}, \mathbf{I})},\\ \z = G_\theta(\bepsilon)}}{\E} \left( \grad_\z \log p(\z \mid I) - \grad_\z \log q_\theta(\z \mid I) \right) \pdv{G_\theta(\bepsilon)}{\theta},  \label{eq: kl grad}
\end{align}
where the expectation is estimated by 1-sample Monte Carlo estimation.
In practice, we follow \citet{yin2311one} and compute the KL divergence between the noised distributions, under the noising schedule of the teacher flow matching model, $p(\z \mid I)$, which allows us to compute the score function $\grad_\z \log p^t(\z \mid I)$.
We estimate the score function $\grad_\z \log q^t_\theta(\z \mid I)$ by learning an additional auxiliary flow matching model $q^t_\phi(\z \mid I)$ on the generated $\z$ sampled from $q_\theta(\z \mid I)$. 
In \cref{sec: exp} (\cref{tab:ablation-additive}), we ablate the effect of the conditioning image reconstruction loss and the KL divergence terms in \cref{eq: image elbo}, and we provide the derivation of \cref{eq: kl grad} in \cref{sec: kl grad derivation}. 

\subsection{Additional 2D supervisions via reward maximization framework}

In addition to the variational bound perspective, \cref{eq: image elbo} can also be interpreted as a KL-regularized reward maximization, where the reward is computed as the negative reconstruction loss of the input image. 
This perspective allows us to use additional 2D supervision beyond log-likelihood of 2D images. 
Any such supervision must respect the ambiguity of image-to-3D generation: the back side of an object is not determined by its front view, and the ground-truth sample in the training set is just one plausible completion among many. 
This requirement precludes pixel-wise reconstruction losses on hidden views, that would penalize valid generations for differing from an arbitrary reference.
We instead seek rewards that assess plausibility, and propose three possibilities below. 

\paragraph{Feature distribution matching.}

The \textit{distribution} of the rendered novel views from generated objects and real objects should match. 
This observation motivates us to use Fr\'echet distance~\cite{yang2026representation} on the image features as a loss. 
Specifically, given a feature extractor, $\phi_e$, we generate $n$ 3D objects and render $k$ views randomly for each object; we then compute the mean and covariance of the $nk$ extracted image features. 
We do the same for real objects in the dataset while using the same input image and views as the generated ones.
Let the means and covariance of features from the generated and the real objects be $(\hat{\boldsymbol{\mu}}_e,\hat{\boldsymbol{\Sigma}}_e)$ and
$(\boldsymbol{\mu}_e,\boldsymbol{\Sigma}_e)$, respectively. 
We minimize the Fr\'echet distance, which is computed as
\begin{equation}
\mathcal{D}_{e}
= 
\|\hat{\boldsymbol{\mu}}_e-\boldsymbol{\mu}_e\|_2^2
+
\operatorname{Tr}
\left(
\hat{\boldsymbol{\Sigma}}_e
+
\boldsymbol{\Sigma}_e
-
2
\left(
\hat{\boldsymbol{\Sigma}}_e
\boldsymbol{\Sigma}_e
\right)^{1/2}
\right). 
\end{equation}
In practice, we use MAE~\cite{he2022masked}, SigLIP 2~\cite{tschannen2025siglip}, and CLIP~\cite{radford2021learning} as feature extractors, for which we compute separate $\mu$ and $\Sigma$ via EMA-based estimators for computational efficiency~\cite{yang2026representation}. 
We apply the distribution matching separately to RGB and alpha maps. 
The resulting loss is
\begin{equation}
\mathcal{L}_{\mathrm{FD}}
=
\sum_{e \in \mathcal{E}}
\left(
\mathcal{D}^{\mathrm{rgb}}_e
+
\lambda_{\alpha}
\mathcal{D}^{\alpha}_e
\right),
\end{equation}
where $\mathcal{E}=\{\mathrm{MAE},\mathrm{SigLIP2},\mathrm{CLIP}\}$, and we use $\lambda_{\alpha} = 0.1$ in our experiments. 
Note that we intentionally do not use Inception as a feature, as FID is used commonly as an evaluation metric.  
This ensures we do not optimize FID and the evaluation is fair. 

\paragraph{Human-preference supervision.}

Fr\'echet distance provides macroscopic, distribution-level guidance, but it does not directly provide sample-level supervision.
To this end, while we cannot directly use reconstruction losses to supervise novel views, we can encourage novel views to become generically higher quality according to some reference-free metric.
For this purpose, we adopt the output of a human preference score model, HPSv3~\citep{ma2025hpsv3}, as another reward.  
Rather than maximizing the HPSv3 score, we use a paired preference model that compares the score of the same novel view between the generated and the reference object in the training set.
Let $h(\cdot)$ be the HPSv3 output logit under a shared prompt. 
We maximize the log-likelihood of a human preferring the generated view over the reference view averaged across $\mathcal{V}_{\mathrm{pref}}$ views: 
\begin{equation}
\mathcal{L}_{\mathrm{pref}}
=
\frac{1}{|\mathcal{V}_{\mathrm{pref}}|}
\sum_{j\in\mathcal{V}_{\mathrm{pref}}}
\mathrm{softplus}\left(h(I_j^{\mathrm{ref}}) - h(\hat{I}_j)\right),
\end{equation}
where $\mathrm{softplus}(x) = \log(1+\exp(x))$.
Intuitively, the loss encourages the generated rendering to approach the perceptual quality of the corresponding reference rendering, rather than maximizing the absolute preference score, which is unbounded and prone to reward hacking. 

\paragraph{Semantic consistency.}

Fr\'echet distance and human-preference score improve the overall quality of novel views, but they are computed agnostically to the actual input view.
To fill this gap, we can encourage the novel views to be semantically similar to the input view, following recent work in 3D large reconstruction models~\cite{jiang2024real3d,reddy2024g3dr}. 
Let $\phi_{\mathrm{CLIP}}$ be the CLIP image encoder and  $\mathcal{V}_{\mathrm{novel}}$ be the rendered novel views.
We maximize a thresholded CLIP cosine similarity between the novel view and the input view:
\begin{equation}
\mathcal{L}_{\mathrm{sem}}
=
\frac{1}{|\mathcal{V}_{\mathrm{novel}}|}
\sum_{j\in\mathcal{V}_{\mathrm{novel}}}
\left[m_{\mathrm{sem}}-s_j\right]_+,
\qquad 
s_j
=
\frac{
\phi_{\mathrm{CLIP}}(I_0)^\top
\phi_{\mathrm{CLIP}}(\hat{I}_j)
}{
\|\phi_{\mathrm{CLIP}}(I_0)\|_2
\|\phi_{\mathrm{CLIP}}(\hat{I}_j)\|_2
},
\end{equation}
where $[x]_+=\max(x,0)$, and we use $m_{\mathrm{sem}} = 0.9$, which is set by computing CLIP similarities between real novel and input views. 
The margin helps stop penalizing a novel view once its semantic agreement with the input image reaches the desired level without requiring novel-views to look exactly like the input view, avoiding any potential Janus problems.

\subsection{Overall objective}

We minimize the total loss:
\begin{equation}
\mathcal{L}
=
\lambda_{\mathrm{rec}}\mathcal{L}_{\mathrm{rec}}
+
\lambda_{\mathrm{FD}}\mathcal{L}_{\mathrm{FD}}
+
\lambda_{\mathrm{pref}}\mathcal{L}_{\mathrm{pref}}
+
\lambda_{\mathrm{sem}}\mathcal{L}_{\mathrm{sem}}
+ 
\lambda_{\mathrm{kl}}\KL,
\label{eq: total loss}
\end{equation}
where $\lambda_*$ are the loss weights controlling the contribution of each objective.
As all rewards / losses are differentiable, the gradients are propagated through reward functions, Gaussian splatting, and the frozen 3DGS decoder to the trainable generator.
In \cref{sec: exp}, we ablate the effect of each loss.

\section{Experiments}
\label{sec: exp}

\begin{figure}[t]
    \centering
    \includegraphics[width=\linewidth]{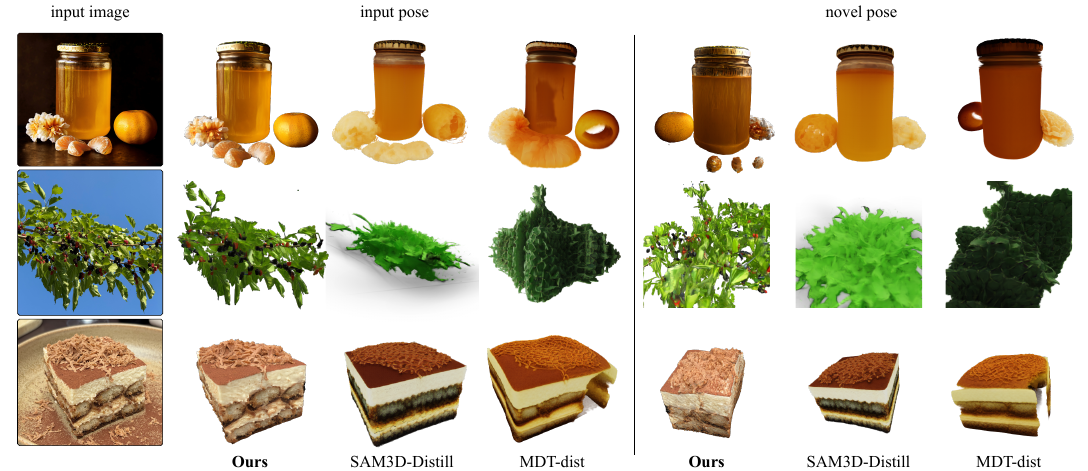}
    \caption{
    \textbf{Qualitative comparison of 1-step 3D generation methods on real image input}. We compare with MDT-dist \citep{zhou2026few} and SAM3D-Distill \citep{chen2026sam}. Our method captures more structure and detail than the baselines. Image credits: \cite{honey,branch}.
    }
    \label{fig:qualitative_results}
\end{figure}

In this section, we first discuss our training data and evaluation protocol.  
We then conduct a series of ablation studies to analyze the effect of reconstructing the input view, the KL regularization, and individual 2D rewards. 
Finally, we compare our final model with existing baselines. 

\subsection{Training setting and evaluation protocol}

For our framework to be most effective, the base generative model should ideally generate 3D outputs in a consistent coordinate system relative to the input view, and also utilize a latent space that is capable of replicating real images.
Thus, we base our implementation on LiTo~\cite{chang2026lito}, as it generates 3D outputs with the input view on the x-axis and lacks the color shift~\cite{xiang2025structured} or lighting requirements~\cite{xiang2025trellis2} of other potential base models. We use LiTo's pretrained 3D latent encoder and decoders and follow their training settings, including data, object normalization, and camera placements.
To fairly compare with existing baselines, we use a consistent input image resolution ($518 \times 518$). 

\paragraph{Dataset.}

We train our models on Objaverse-XL~\cite{deitke2023objaverse}, using the same training, validation, and test splits as LiTo~\cite{chang2026lito}.
The data is based on the 500 thousand samples filtered by \citet{xiang2025structured}, but unlike them, who used all of them as training data, we split them into training, validation, and test sets with 8:1:1 ratios. 
For numerical evaluation, we utilize 1000 objects from the test set. 
For each object, one view is provided to the model as the conditioning image, while the remaining views are used to evaluate the generated 3D object from unseen viewpoints.

\paragraph{Training details.}

We first train a base MeanFlow model~\cite{geng2026mean, zhang2026alphaflow} that will be used as initialization of our single- and 4-step models.
For the four-step setting, we additionally experiment with a DMD-distilled LiTo model.
We adopted a few improvements from recent literature~\cite{singh2026luce} to the original LiTo model. 
Please refer to \Cref{sec:training_details_appendix} for details about the LiTo and base models. 
Note that we compare against the improved LiTo model.

After the base models are trained, we finetune them with our proposed loss in \cref{sec: method}. 
2D losses are calculated by rendering Gaussians decoded from generated latents.
For simplicity, as all of our proposed rewards are differentiable, we directly backpropagate the reward gradient rather than rely on a policy gradient-based approach~\cite{clark2024draft,jiang2026dmdr,xu2023imagereward}. In the four-step setting, to reduce compute requirements and avoid gradient explosion, we rely on DRaFT-1~\cite{clark2024draft} for stable and efficient training.
When training with the KL divergence, we train the auxiliary flow matching model, $q^t_\phi(\z \mid I)$, every iteration by sampling from $q_\theta(\z \mid I)$, and we train $q_\theta(\z \mid I)$ every 10 iterations. 
We use the improved LiTo model for the flow matching teacher $\grad_\z \log p^t(\z \mid I)$ with a CFG scale of 3.

We use ADAMW~\cite{loshchilov2018decoupled} for optimization. 
All models use a 2000-step linear warmup from $1 \times 10^{-8}$. 
The auxiliary flow matching model warms up to a peak learning rate of $1 \times 10^{-5}$ in both settings. 
For the generator, the peak learning rate is $1 \times 10^{-5}$ for the MeanFlow-initialized model and $1 \times 10^{-6}$ for the DMD-initialized model.
Unless otherwise noted, all training was performed with a batch size of 64.

\paragraph{Metrics.}
For novel views, we report Fr\'echet Inception Distance (FID) and Kernel Inception Distance
(KID)~\cite{parmar2021cleanfid}, as well as PickScore~\cite{kirstain2023pick}, which predicts human preferences, and SigLIP2 cosine similarity~\cite{tschannen2025siglip}, which measures semantic consistency to the input view. 
Note that Inception is not used in our training objective to avoid corrupting FID/KID. 
For input views, we report FID as well as LPIPS~\cite{zhang2018unreasonable, johnson2016perceptual}. 
We do not use LPIPS for novel views because a single conditioning image does not uniquely determine the appearance of unobserved regions. 
To evaluate geometry-only performance, we also calculate Uni3D~\cite{zhou2024uni3d} alignment of the decoded mesh with the corresponding CLIP feature of the input image.
For our ablations, as our models share the same latent space as LiTo, we additionally report the log-likelihood of the generated 3D latents computed by the multi-step teacher LiTo model using the instantaneous change-of-variable method~\cite{chen2018neural}. 
The log-likelihood of LiTo latents measures the quality of 3D geometry and view-dependent appearance, as well as adherence to the original tokenizer latent distribution.
To quantify these components, we additionally measure flattening along the optical axis (``dflat''), occupancy/point cloud decoder alignment (``dIoU'') and zeroth degree spherical harmonic strength (``dL0'') in our ablations --- see \Cref{sec: eval details} for more details on how they are calculated.
For readability, we scale LPIPS and KID values by 1e-2 and 1e-3, respectively.

\subsection{Effect of 2D image supervision}

\paragraph{Loss ablation.} To start, we first study how each component of our image-level supervision contributes to performance. We run a small ablation in the 1-step setting at 48k training iterations, with results shown in \cref{tab:ablation-additive}.

First, we show the impact of using a conditioning image reconstruction loss alone and when combined with KL-divergence minimization. 
Conditioning loss alone can be seen to significantly improve input view performance, but overall structure deteriorates as illustrated by the drop in geometry, latent and view-dependence metrics. 
Incorporating the KL term with the conditioning image reconstruction loss mitigates the issues, while preserving most performance gain in input image consistency. It also outperforms training with the KL term alone across most image-based metrics, at a small cost in geometry, latent and view-dependence metrics.

Next, we evaluate the impact of feature distribution matching, human-preference, and semantic consistency. 
Both feature distribution matching and semantic consistency significantly improve the performance of novel view, preference and alignment metrics, and produce gains in some geometry, latent and view-dependence metrics. Human-preference supervision primarily seems to improve preference and geometry metrics. 
None of these additional rewards significantly impact input view fidelity.
Finally, we show the performance of our final recipe (see \cref{sec:training_details_appendix}). 
It can be seen that combining all of our proposed rewards yields a model with the best performance over most image and geometry metrics, and competitive results for latent and view-dependence metrics.

\paragraph{Distillation method comparison.}
Next, we compare our recipe against alternative approaches for obtaining few-step models. 
In the 1-step setting (\Cref{tab:compress_comp}(a)), we benchmark a 48k iteration checkpoint against MeanFlow~\cite{geng2026mean} and DMD~\cite{yin2311one} trained for a matching number of iterations. 
Applying our supervision on top of a MeanFlow initialization consistently improves over both baselines despite similar training iteration.
We observe the same trend in the 4-step setting (\Cref{tab:compress_comp}(b)), where we additionally apply our 2D supervision to a DMD base model. 
At 128k training iterations, this variant yields slightly worse novel-view but better input-view metrics compared to a 4-step MeanFlow base model trained under the same losses, and both surpass MeanFlow-only and DMD-only training. 
Our supervision can be seen to be complementary to the choice of base distillation method rather than tied to a particular one, and applicable to models that use more than a single step.

\subsection{Comparison with state-of-the-art}

\paragraph{Models and baselines.}
For our 1-step model, we run our proposed supervision on a MeanFlow base for 170k iterations with a batch size of 256. 
Our 4-step models use a batch size of 128, with 180k and 280k iterations on the MeanFlow and DMD base models, respectively. 
For few-step baselines, we compare with MDT-dist~\citep{zhou2026few} and SAM3D-Distill~\citep{chen2026sam}. 
To get a sense of upper-bound performance, we also evaluate the multi-step generative models of the improved LiTo model~\cite{chang2026lito}, the full SAM3D~\cite{chen2026sam}, Fast-SAM3D~\cite{feng2026fast}, and TRELLIS~\cite{xiang2025structured}. 
For the two-stage SAM3D/Fast-SAM3D/MDT-dist/TRELLIS pipelines, the reported number of steps is applied to both generative stages. 
For these methods, we additionally perform post-generation optimization to mitigate potential object pose misalignment. 
The operation improves evaluation metrics significantly, and we do not include the optimization runtime.   
See \cref{sec: eval details} for details.

\begin{table}[t]
\caption{\textbf{Quantitative comparison of few-step 3D generation methods}. The runtime measures everything from image to 3D latents on a B200 GPU.}
\label{tab:quantitative_comparison}
\centering
\begin{adjustbox}{max width=\linewidth}
    \begin{tabular}{lrrrrrrrrrr}
	\toprule
	& \multicolumn{2}{c}{input view} & \multicolumn{2}{c}{novel view} & \multicolumn{2}{c}{preference} & \multicolumn{2}{c}{alignment} & \multicolumn{1}{c}{geom} & \multicolumn{1}{c}{\multirow[b]{2}{*}{\makecell{runtime \\ (ms) $\downarrow$}}}\\
	\cmidrule(lr){2-3}
	\cmidrule(lr){4-5}
	\cmidrule(lr){6-7}
	\cmidrule(lr){8-9}
    \cmidrule(lr){10-10}
	method & fid$\downarrow$ & lpips$\downarrow$ & fid$\downarrow$ & kid$\downarrow$ & pick$\uparrow$ & hps$\uparrow$ & siglip$\uparrow$ & clip$\uparrow$ & uni3d$\uparrow$ & \\
	\toprule
	\multicolumn{11}{l}{(\textbf{a) 1-step}}\\
	ours & \cellcolor{tabthird}27.11 & \cellcolor{tabthird}11.06 & \cellcolor{tabthird}13.14 & \cellcolor{tabthird}1.64 & \cellcolor{tabsecond}19.67 & \cellcolor{tabthird}3.872 & \cellcolor{tabfirst}0.887 & \cellcolor{tabfirst}0.906 & \cellcolor{tabthird}0.381 & \cellcolor{tabfirst}67.5 \\

	SAM3D-Distill~\cite{chen2026sam} & 56.93 & 17.26 & 28.35 & 7.13 & 19.43 & 2.616 & 0.844 & 0.858 & 0.360 & 312.3 \\
	MDT-dist~\cite{zhou2026few} & 56.79 & 18.30 & 24.92 & 6.36 & 19.53 & 3.184 & 0.855 & 0.866 & 0.355 & \cellcolor{tabsecond}150.3 \\

	\midrule
	\multicolumn{11}{l}{(\textbf{b) 4-step}}\\
    ours (DMD init) & \cellcolor{tabfirst} 24.73 & \cellcolor{tabfirst} 10.59 & \cellcolor{tabfirst} 10.21 & \cellcolor{tabfirst} 0.886 & \cellcolor{tabthird} 19.66 & \cellcolor{tabfirst} 4.065 & \cellcolor{tabthird} 0.882 & \cellcolor{tabthird}  0.899 & \cellcolor{tabsecond} 0.383 & \cellcolor{tabthird}222.3 \\
    ours (MF init) & \cellcolor{tabsecond} 26.63 & \cellcolor{tabsecond} 10.96 & \cellcolor{tabsecond} 11.24 & \cellcolor{tabsecond} 0.985 & \cellcolor{tabfirst} 19.68 & \cellcolor{tabsecond} 4.033 & \cellcolor{tabsecond} 0.883 & \cellcolor{tabsecond} 0.903 & 0.380 & 249.0\\
	SAM3D-Distill~\cite{chen2026sam} & 49.35 & 14.78 & 21.39 & 4.82 & 19.52 & 3.780 & 0.868 & 0.878 & \cellcolor{tabfirst}0.385 & 713.6 \\
	MDT-dist~\cite{zhou2026few} & 48.66 & 17.13 & 17.29 & 3.61 & 19.54 & 3.663 & 0.871 & 0.883 & \cellcolor{tabfirst}0.385 & 458.9 \\

	\midrule
	\multicolumn{11}{l}{(\textbf{c) 25-step}}\\
	\textcolor[RGB]{128,128,128}{LiTo~\cite{chang2026lito}} & \textcolor[RGB]{128,128,128}{25.90} & \textcolor[RGB]{128,128,128}{10.53} & \textcolor[RGB]{128,128,128}{10.06} & \textcolor[RGB]{128,128,128}{1.05} & \textcolor[RGB]{128,128,128}{19.64} & \textcolor[RGB]{128,128,128}{4.123} & \textcolor[RGB]{128,128,128}{0.884} & \textcolor[RGB]{128,128,128}{0.900} & \textcolor[RGB]{128,128,128}{0.395} & \textcolor[RGB]{128,128,128}{4999.8} \\
	\textcolor[RGB]{128,128,128}{SAM3D~\cite{chen2026sam}} & \textcolor[RGB]{128,128,128}{46.09} & \textcolor[RGB]{128,128,128}{13.79} & \textcolor[RGB]{128,128,128}{18.36} & \textcolor[RGB]{128,128,128}{3.46} & \textcolor[RGB]{128,128,128}{19.59} & \textcolor[RGB]{128,128,128}{4.047} & \textcolor[RGB]{128,128,128}{0.874} & \textcolor[RGB]{128,128,128}{0.887} & \textcolor[RGB]{128,128,128}{0.392} & \textcolor[RGB]{128,128,128}{3824.8} \\
	\textcolor[RGB]{128,128,128}{TRELLIS~\cite{xiang2025structured}} & \textcolor[RGB]{128,128,128}{43.26} & \textcolor[RGB]{128,128,128}{16.40} & \textcolor[RGB]{128,128,128}{12.48} & \textcolor[RGB]{128,128,128}{1.31} & \textcolor[RGB]{128,128,128}{19.59} & \textcolor[RGB]{128,128,128}{4.348} & \textcolor[RGB]{128,128,128}{0.878} & \textcolor[RGB]{128,128,128}{0.890} & \textcolor[RGB]{128,128,128}{0.390} & \textcolor[RGB]{128,128,128}{2772.6} \\
	\textcolor[RGB]{128,128,128}{Fast-SAM3D~\cite{feng2026fast}} & \textcolor[RGB]{128,128,128}{48.28} & \textcolor[RGB]{128,128,128}{14.87} & \textcolor[RGB]{128,128,128}{17.94} & \textcolor[RGB]{128,128,128}{2.98} & \textcolor[RGB]{128,128,128}{19.46} & \textcolor[RGB]{128,128,128}{2.898} & \textcolor[RGB]{128,128,128}{0.869} & \textcolor[RGB]{128,128,128}{0.877} & \textcolor[RGB]{128,128,128}{0.385} & \textcolor[RGB]{128,128,128}{1833.1} \\
	\bottomrule
\end{tabular}

\end{adjustbox}
\end{table}

\begin{table}[t]
\caption{\textbf{Small-scale ablation study of different losses in a 1-step setting.} ``cr" is short for ``conditioning reconstruction loss". ``clip", ``fd" and ``hps" refer to our proposed semantic consistency, feature-distribution matching and human-preference supervision rewards, respectively. The base model is the 1-step MeanFlow initialization.}
\label{tab:ablation-additive}
\centering
\begin{adjustbox}{max width=\linewidth}
    \begin{tabular}{lrrrrrrrrrrrrr}
\toprule
& \multicolumn{2}{c}{input view} & \multicolumn{2}{c}{novel view} & \multicolumn{2}{c}{preference} & \multicolumn{2}{c}{alignment} & \multicolumn{2}{c}{geometry} & \multicolumn{2}{c}{latent} & \multicolumn{1}{c}{view dep}\\
\cmidrule(lr){2-3}
\cmidrule(lr){4-5}
\cmidrule(lr){6-7}
\cmidrule(lr){8-9}
\cmidrule(lr){10-11}
\cmidrule(lr){12-13}
\cmidrule(lr){14-14}
method & fid$\downarrow$ & lpips$\downarrow$ & fid$\downarrow$ & kid$\downarrow$ & pick$\uparrow$ & hps$\uparrow$ & siglip$\uparrow$ & clip$\uparrow$ & uni3D$\uparrow$ & dflat$\downarrow$ & nll$\downarrow$ & dIoU$\downarrow$ & dL0$\downarrow$\\
\toprule
base & 73.50 & 15.20 & 55.14 & 27.26 & 19.38 & 1.068 & 0.843 & 0.851 & 0.350 & 0.040 & -0.294 & 0.065 & 0.038 \\
\midrule
+ cr  & \cellcolor{tabfirst} 27.93 & \cellcolor{tabfirst} 10.80 & 37.99 & 16.00 & \cellcolor{tabsecond} 19.59 & 2.248 & 0.861 & 0.879 & 0.343 & 0.075 & 0.123 & 0.320 & 0.102\\
+ kl & 38.98 & 13.17 & 25.82 & 8.27 & 19.47 & 2.370 & 0.868 & 0.882 & \cellcolor{tabsecond} 0.362 & \cellcolor{tabthird} 0.025 &  \cellcolor{tabfirst} -0.796 & \cellcolor{tabfirst} 0.001 & \cellcolor{tabsecond} 0.031 \\
+ cr + kl & 33.71 & 12.00 & 26.10 & 8.13 & 19.53 & 2.634 & 0.866 & \cellcolor{tabthird} 0.884 & 0.353 & 0.079 &  \cellcolor{tabfirst} -0.796 & 0.012 & 0.047\\
\midrule
+ cr + kl + clip & 32.47 & \cellcolor{tabsecond} 11.70 & \cellcolor{tabsecond} 18.81 & \cellcolor{tabsecond} 4.70 & \cellcolor{tabfirst} 19.60 & \cellcolor{tabthird} 3.076 & \cellcolor{tabsecond} 0.875 & \cellcolor{tabfirst} 0.896 & \cellcolor{tabfirst} 0.364 & 0.176 & \cellcolor{tabthird}-0.735 & \cellcolor{tabthird} 0.008 & 0.037\\
+ cr + kl + fd & \cellcolor{tabthird} 31.89 & \cellcolor{tabthird} 11.82 & \cellcolor{tabthird} 19.03 & \cellcolor{tabthird} 4.78 & \cellcolor{tabthird} 19.58 & \cellcolor{tabsecond} 3.109 & \cellcolor{tabthird} 0.872 & \cellcolor{tabsecond} 0.891 & \cellcolor{tabthird} 0.358 & \cellcolor{tabsecond} 0.023 & \cellcolor{tabsecond} -0.746 & \cellcolor{tabfirst} 0.001 & \cellcolor{tabthird}0.035\\
+ cr + kl + hps & 37.82 & 12.15 & 25.97 & 8.09 & 19.55 & 2.934 & 0.867 & 0.882 & 0.357 & 0.043 & -0.681 & \cellcolor{tabsecond} 0.006 & \cellcolor{tabfirst} 0.030\\
\midrule
all & \cellcolor{tabsecond} 31.71 & 11.83 & \cellcolor{tabfirst}  16.38 & \cellcolor{tabfirst}  3.25 & \cellcolor{tabfirst} 19.60 & \cellcolor{tabfirst} 3.336 & \cellcolor{tabfirst}  0.878 & \cellcolor{tabfirst} 0.896 & \cellcolor{tabfirst} 0.364 & \cellcolor{tabfirst} 0.015 & -0.704 & \cellcolor{tabsecond} 0.006 & \cellcolor{tabsecond}0.031\\
\bottomrule
\end{tabular}

\end{adjustbox}
\end{table}

\begin{table}[t]
\caption{\textbf{Small-scale comparison of different methods for few-step compression}.}
\label{tab:compress_comp}
\centering
\begin{adjustbox}{max width=\linewidth}
    \begin{tabular}{lrrrrrrrrr}
    \toprule
    & \multicolumn{2}{c}{input view} & \multicolumn{2}{c}{novel view} & \multicolumn{2}{c}{preference} & \multicolumn{2}{c}{alignment} & \multicolumn{1}{c}{latent}\\
    \cmidrule(lr){2-3}
    \cmidrule(lr){4-5}
    \cmidrule(lr){6-7}
    \cmidrule(lr){8-9}
    \cmidrule(lr){10-10}
    method & fid$\downarrow$ & lpips$\downarrow$ & fid$\downarrow$ & kid$\downarrow$ & pick$\uparrow$ & hps$\uparrow$ & siglip$\uparrow$ & clip$\uparrow$ & nll$\downarrow$ \\
    \toprule
    \multicolumn{10}{c}{(\textbf{a) 1-step}}\\
    \midrule
    meanflow~\cite{geng2026mean} & \cellcolor{tabsecond} 73.50 & \cellcolor{tabsecond} 15.20 & \cellcolor{tabsecond} 55.14 & \cellcolor{tabsecond} 27.26 & \cellcolor{tabsecond} 19.38 & \cellcolor{tabsecond} 1.068 & \cellcolor{tabsecond} 0.843 & \cellcolor{tabsecond} 0.851 & -0.294 \\
    DMD~\cite{yin2311one} & 253.4 & 20.41 & 210.6 & 155.7 & 19.01 & -6.632 & 0.655 & 0.731 & \cellcolor{tabsecond} -0.300 \\
    \midrule
    ours (meanflow init) & \cellcolor{tabfirst} 31.71 & \cellcolor{tabfirst}  11.83 & \cellcolor{tabfirst} 16.38 & \cellcolor{tabfirst}  3.25 & \cellcolor{tabfirst}  19.60 & \cellcolor{tabfirst}  3.336 & \cellcolor{tabfirst}  0.878 & \cellcolor{tabfirst}  0.896 & \cellcolor{tabfirst} -0.704 \\
    \bottomrule\\
    \multicolumn{10}{c}{(\textbf{b) 4-step}}\\
    \midrule
    meanflow~\cite{geng2026mean} & 34.31 & 11.95 & 16.52 & 3.48 & 19.59 & 3.182 & 0.873 & 0.892 & -1.052 \\
    DMD~\cite{yin2311one} & 27.85 & 11.40 & 15.39 & 3.86 & 19.59 & 3.488 & 0.872 & 0.891 & \cellcolor{tabsecond} -1.245 \\
    \midrule
    ours (meanflow init) & \cellcolor{tabsecond} 26.09 & \cellcolor{tabsecond} 11.06 & \cellcolor{tabfirst} 10.97 & \cellcolor{tabfirst} 1.00 & \cellcolor{tabfirst} 19.65 & \cellcolor{tabfirst} 3.943 & \cellcolor{tabfirst} 0.883 & \cellcolor{tabfirst} 0.901 & -1.176\\
    ours (DMD init) & \cellcolor{tabfirst} 25.51 & \cellcolor{tabfirst} 10.62 & \cellcolor{tabsecond} 11.97 & \cellcolor{tabsecond} 1.87 & \cellcolor{tabsecond} 19.61 & \cellcolor{tabsecond} 3.740 & \cellcolor{tabsecond} 0.879 & \cellcolor{tabsecond} 0.896 & \cellcolor{tabfirst} -1.285 \\
    \bottomrule
\end{tabular}

\end{adjustbox}
\end{table}

\paragraph{Quantitative results.}

\Cref{tab:quantitative_comparison}(a) shows quantitative evaluation results in the 1-step setting. 
Our 1-step model can be seen to clearly outperform the baselines across all metrics, even on hold-out metrics not seen during training, while running more than twice as fast.
A similar trend holds in the 4-step setting in \Cref{tab:quantitative_comparison}(b) --- both our DMD and MeanFlow-initialized models significantly outperform the baselines across a vast majority of metrics in a fraction of the runtime.
Interestingly, our 1-step model boasts better alignment scores compared to our 4-step variants; we attribute this to the computational and numerical difficulties of multi-step training, which we currently tackle by training only the last  step~\cite{clark2024draft}.

\paragraph{Qualitative results.}

\Cref{fig:qualitative_results} shows qualitative comparisons in the single-step setting on real photos. 
MDT-dist and SAM3D-Distill exhibit significant structural changes, noticeable color drift and substantial loss of fine texture detail, particularly for objects with complex geometry and appearance. 
In contrast, our approach is faithful to the conditioning image while maintaining consistency in unseen views. 
We show more results in \Cref{fig:qual_step_1} and \Cref{fig:qual_step_2} in the appendix, where we also show 4-step outputs from the few-step baselines and 20-step generations from the improved LiTo model, SAM3D and TRELLIS models. 
Our method can be seen to maintain a better input fidelity compared to the baselines. \textbf{Please see the supplemental website for video visualizations.}

\section{Limitations}
While effective, our proposed image supervision induces additional computational training cost over standard few-step training. 
It requires decoding a 3D asset, rendering the output, and computing image-space rewards. 
However, the memory costs can be mitigated via gradient checkpointing, and this overhead is confined to training: the resulting model has identical architecture and inference cost as the base model.
While the 4-step FLiTo achieves close FID to the 25-step teacher LiTo model, there is still a quality gap between the 1-step FLiTo model and the teacher.
Fully recovering the quality of a multi-step 3D generator under highly compressed sampling remains an open problem. 
Closing this gap could require more sophisticated forms of 2D supervision, such as adversarial supervision~\cite{chan2022efficient,yin2024improved} or powerful 2D model distillation~\cite{poole2022dreamfusion,wang2023prolificdreamer}. 
We leave these directions as interesting future work.

\subsection*{Author Contributions}

All authors aided with paper writing, project planning and experiment discussion. 

\paragraph{Framing.} Rick Chang and Oncel Tuzel led overall project direction and prioritization.

\paragraph{Method.} Rick Chang derived the variational lower bound framework, and developed the feature-distribution matching supervision. Dorian Chan developed the initial platforms for DMD-style KL divergence, human-preference supervision and semantic consistency which Rick Chang later refined. Niki Nezakati explored alternative forms of supervision that inspired the final method design. Muhammed Kocabas, Oncel Tuzel and Vishwanath Saragadam contributed ideas during project discussions.

\paragraph{Writing.} Niki Nezakati wrote the initial draft, which Dorian Chan and Rick Chang later refined. Vishwanath Saragadam, Muhammed Kocabas and Oncel Tuzel provided detailed feedback.

\paragraph{Model training.} Dorian Chan and Rick Chang led final model training --- Rick Chang trained the base MeanFlow and DMD models, while Dorian Chan trained the final FLiTo models. Niki Nezakati, Dorian Chan and Rick Chang trained earlier model versions. Rick Chang developed the final training platform.

\paragraph{Experiments.} Niki Nezakati and Dorian Chan developed the evaluation pipeline for quantitative results. Niki Nezakati developed the framework for comparing baseline methods with FLiTo. Dorian Chan ran the final ablation studies, while Rick Chang and Muhammed Kocabas completed the final quantitative comparison with third-party baselines. Niki Nezakati, Dorian Chan, and Rick Chang developed the qualitative paper figures, while Dorian Chan and Rick Chang created the website.

\bibliographystyle{plainnat} 
\bibliography{iclr/main}

\clearpage
\appendix
\section*{APPENDIX}
\label{sec: appendix}

\section{Derivation of gradient of KL divergence}
\label{sec: kl grad derivation}

Here, we derive \cref{eq: kl grad}.  
\begin{align}
\mathrm{KL}\left(q_\theta(\z \mid I) \parallel p(\z \mid I) \right)
=
\underset{\mathbf{z}\sim q_\theta(\mathbf{z}\mid I)}{\E}
\log q_\theta(\mathbf{z}\mid I) - \log p(\mathbf{z}\mid I)
\\
= \underset{\boldsymbol{\epsilon} \sim \mathcal{N}(\mathbf{0},\mathbf{I})}{\E} 
\log q_\theta(G_\theta(\boldsymbol{\epsilon})\mid I)
-
\log p(G_\theta(\boldsymbol{\epsilon})\mid I). 
\end{align}

Taking the gradient with respect to $\theta$ gives
\begin{align}
\grad_\theta
\KL\left(q_\theta\,\|\,p\right) = 
\underset{\boldsymbol{\epsilon}}{\E} \ 
\grad_\theta
\log q_\theta(G_\theta(\boldsymbol{\epsilon}) \mid I)
-
\grad_\theta
\log p(G_\theta(\boldsymbol{\epsilon}) \mid I).
\end{align}

Using the chain rule,
\begin{align}
& \grad_\theta
\log q_\theta(G_\theta(\boldsymbol{\epsilon})\mid I) =
\left.
\grad_\theta
\log q_\theta(\z \mid I) \, 
\right|_{\z = G_\theta(\boldsymbol{\epsilon})}
+
\grad_{\z} \log q_\theta(\z \mid I) \, \pdv{G_\theta(\bepsilon)}{\theta},
\\
& \grad_\theta
\log p(G_\theta(\bepsilon) \mid I)
=
\grad_{\z}
\log p(\z \mid I)
\pdv{G_\theta(\bepsilon)}{\theta},
\end{align}
since $p(\mathbf{z}\mid I)$ is independent of $\theta$.

Therefore,
\begin{align}
\grad_\theta
\KL\left(q_\theta \mid p \right)
=
\underset{\bepsilon}{\E}
\Bigg[
&
\left.
\grad_\theta
\log q_\theta(\z \mid I)
\right|_{\z = G_\theta(\bepsilon)}
+
\Big(
\grad_{\z}\log q_\theta(\z \mid I)
-
\grad_{\z}\log p(\z \mid I)
\Big)
\pdv{G_\theta(\bepsilon)}{\theta}
\Bigg].
\end{align}

The first term vanishes in expectation due to the score-function identity:
\begin{align}
& \underset{\bepsilon}{\E} \left.
\grad_\theta
\log q_\theta(\z \mid I)
\right|_{\z = G_\theta(\bepsilon)} 
= 
\underset{\z \sim q_\theta}{\E}
\left[
\grad_\theta
\log q_\theta(\z \mid I)
\right] 
\\
= & 
\int q_\theta(\z \mid I) \grad_\theta \log q_\theta(\z \mid I)  \dd{\z}
= 
\int \frac{q_\theta(\z \mid I)}{q_\theta(\z \mid I)} \grad_\theta q_\theta(\z \mid I) \dd{\z}
\\
= & 
\grad_\theta \int q_\theta(\z \mid I) \dd{\z}
= 
\grad_\theta 1 = 0.
\end{align}

Hence,
\begin{equation}
\boxed{
\grad_\theta
\KL\left(
q_\theta(\z \mid I)
\parallel p(\z \mid I)
\right)
=
\underset{
\substack{
\bepsilon \sim \mathcal{N}(\mathbf{0},\mathbf{I}),\\
\z=G_\theta(\bepsilon)
}
}{\E}
\left[
\left(
\grad_{\z}\log q_\theta(\z \mid I)
-
\grad_{\z}\log p(\z \mid I)
\right)
\pdv{G_\theta(\bepsilon)}{\theta}
\right].
}
\end{equation}

\section{More training details}
\label{sec:training_details_appendix}

\paragraph{Improved LiTo flow matching.} 

We finetune the public LiTo generative model checkpoint~\cite{chang2026lito}, which has 28 blocks, 1152 feature dimension, 16 heads, and 4608-dimensional MLPs. 
We make two improvements, following recent advancement in the literature.  
First, instead of using just the final embeddings of DINOv2-large, we follow Luce~\cite{singh2026luce} and incorporate intermediate feature as well --- we concatenate the outputs of layer 4, 11, 17, and 23 along the channel dimension as input into the flow matching model. 
Second, inspired by SAM3D \cite{chen2026sam}, we incorporate alpha as an additional input via the learnable linear patchification. 
We finetune for 945k iterations with a batch size of 256 with these adjustments.
The two improvements provide additional information about the input image, and in our experiments, significantly improve upon the original LiTo model. 

\paragraph{MeanFlow training.} 

In practice, to stabilize training, we utilize AlphaFlow~\cite{zhang2026alphaflow}, which uses a predetermined training curriculum from typical flow matching training, consistency, to MeanFlow training. 
We adopt LiTo's model architecture but replace all LayerNorm with RMSNorm, following~\citet{geng2026improved}, which we found stabilizes training. 
Like \citet{geng2026improved}, we also input the start and end flow-matching times as input tokens.
We slightly increase model size relative to the original LiTo flow matching architecture --- we use 30 blocks, 1536 feature dimension, 24 heads, and 4608-dimensional MLPs. This raises the total parameter count from 626.7 to 727.0 million parameters~(\cref{table: param}).

\paragraph{DMD.} 

We distill the above improved LiTo flow-matching model via DMD~\cite{yin2311one,yin2024improved}, with the absolute time-agnostic weighting used in the official DMD implementation. 
Following DMD2, we use a two time-scale update rule instead of a regression loss, with 10 auxiliary flow matching iterations for every generator iteration.
We do not use an additional GAN discriminator on the generated latents;
The teacher velocity is computed with a CFG scale of 3.

\paragraph{Loss weight details.} 

For our final recipe, we used $\lambda_\mathrm{rec} = 1$, $\lambda_{\mathrm{FD}} = 1$, $\lambda_{\mathrm{pref}} = 1\times10^{-3}$, $\lambda_{\mathrm{sem}}=0.255$, and $\lambda_{\mathrm{kl}} = 1$. 
$\lambda_{\mathrm{pref}}$ and $\lambda_{\mathrm{sem}}$ were selected by calculating the gradient norm produced by each loss at iteration 0 of 2D supervision, and normalizing them relative to the gradient norm of feature-distribution matching.

\section{Evaluation details}
\label{sec: eval details}

We use the same evaluation set as LiTo~\cite{chang2026lito}, which contains 1000 unseen objects from ObjaverseXL. 
For each object (normalized from [-1, 1]), we randomly select a camera pose looking at the origin from 1.75 to 5.0 units away as the input conditioning view, with FOV set such that the object fills most of it.
For evaluation, we render 8 views per object with cameras at radius 4 from the origin. Azimuths are uniformly spaced every $45^\circ$, with a random jitter in $[-22.5^\circ,22.5^\circ]$. The elevation is selected randomly from $[0^\circ, 30^\circ]$.

\paragraph{Inference settings.}

\begin{figure*}[t]                      
    \centering
    \includegraphics[width=\linewidth]{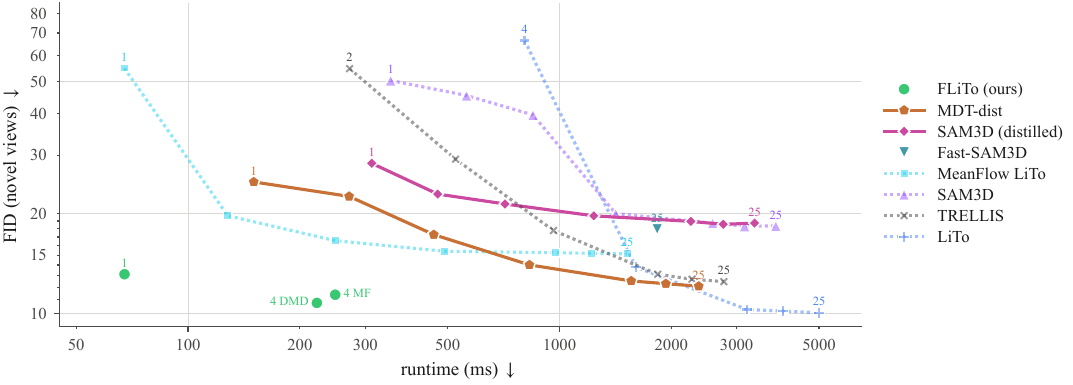}
    \caption{\textbf{FID \vs runtime.}  The figure shows the novel-view FID and the total generation runtime on B200 for all methods we compare in the paper. For methods that support different number of ODE integration steps, we evaluate them at 1, 2, 4, 8, 16, 20, 25 steps. The number of steps are labeled by the markers.  For TRELLIS and LiTo, we only show number of steps starting from 2 and 4, respectively, as they are trained to use small number of steps and generate low-quality samples in few-step settings. Both x and y axes are in log-scale. }
    \label{figure: detail fid vs runtime}
\end{figure*}

To fairly evaluate all baselines (LiTo~\cite{chang2026lito}, SAM3D~\cite{chen2026sam}, TRELLIS~\cite{xiang2025structured}, MDT-dist~\cite{zhou2026few}, Fast-SAM3D~\cite{feng2026fast}), we use their released checkpoint (besides LiTo, which we use the checkpoint with the improvements mentioned in \cref{sec:training_details_appendix}) and their released inference settings (ODE sampler and classifier-free guidance (CFG) scales).  
Specifically, LiTo uses Heun with CFG scale = 3; SAM3D uses Euler with CFG scale = 8 for sparse structure generation and CFG scale = 2 for texture generation;  SAM3D (distilled) uses the distillation mode without CFG and typical texture generation with Euler and CFG scale = 2; SAM3D (both distilled) uses Euler and without CFG;  Fast-SAM3D follows SAM3D's setting with 25 steps;  TRELLIS uses CFG scale = 6 for both sparse structure and slat generation; MDT-dist uses CFG scale = 6 for sparse structure generation and CFG scale = 2 for slat generation. 
SAM3D (distilled) is official distillation setting, as opposed to SAM3D (both distilled)~\cite{chen2026sam}.
Note that inference settings affect number of function evaluations of individual methods --- the relationship can be seen in \cref{table: runtime}. 
Thus we study the relationship between the generation quality and the runtime to generate the 3D latents by varying the number of ODE integration steps. 
As shown in \cref{figure: detail fid vs runtime}, this analysis allows us to identify the tradeoff between generation quality and runtime of individual methods. 

\paragraph{Post-generation pose optimization.}

\begin{figure*}[t]                      
    \centering
    \includegraphics[width=\linewidth]{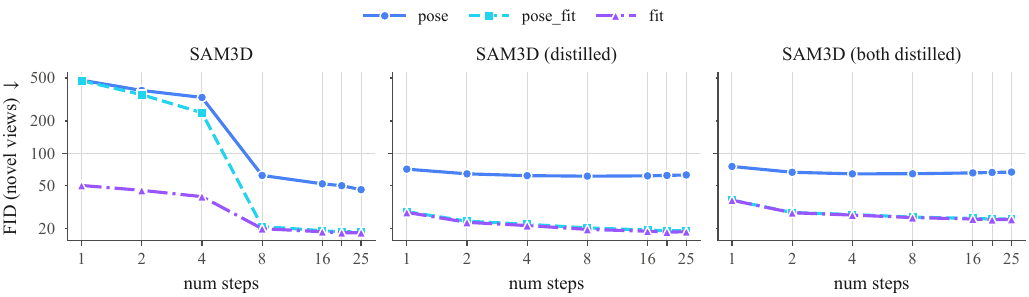}
    \caption{The figure shows the effect of pose optimization after generation. While SAM3D has a pose decoder, it might predict a different scene scale than that in the validation set, causing large FID (labeled as \texttt{pose}). To fairly compare with SAM3D and its variants, we optimize the scale and camera location, initialized by those prediced by the pose decoder (\texttt{pose\_fit}) and randomly (\texttt{fit}), while keeping the predicted rotation matrix. The optimization maximizes the intersection over union between the rendered generated object's alpha map and the input alpha map with ADAM with 200 steps and a fixed learning rate (0.03). The pose optimization improves the FID values significantly. Hence, in our reported evaluations, we use the results from $\texttt{fit}$ for SAM3D and its variants, including Fast-SAM3D. Note that we do not count the time used by pose optimization into the total runtime.}
    \label{figure: sam3d pose fit}
\end{figure*}

\begin{figure*}[t]                      
    \centering
    \includegraphics[width=0.9\linewidth]{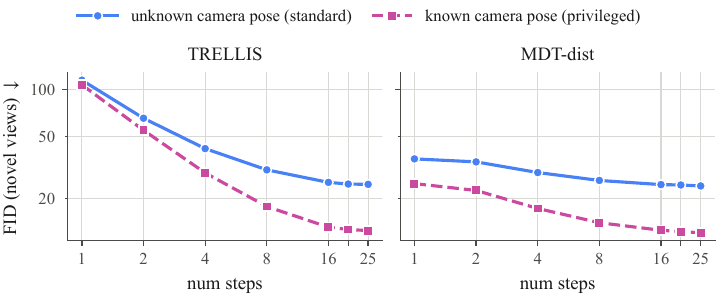}
    \caption{The figure shows the effect of known camera pose to evaluation of TRELLIS and MDT-dist.  As TRELLIS and MDT-dist generates objects in the unknown object coordinate (\ie, as artists would have created them in Blender), the generated objects do not necessary align with the input image.  When evaluating TRELLIS and MDT-dist, we additionally transform the evaluation cameras to the object coordinate using the input camera poses in the evaluation set. Note that this is a privileged information as typically we do not know the relation transformation between the input camera and the object. As can be seen, this operation improves novel-view FID significantly. Hence in the paper, we report TRELLIS and MDT-dist results from \texttt{known camera pose (privileged)}. }
    \label{figure: trellis pose fit}
\end{figure*}

We notice the relative pose between the generated object and the evaluation cameras can affect the evaluation results. 
This effect is significant for methods like TRELLIS and MDT-dist that generate objects in the object coordinate (and hence the generated objects do not align with the input images), as well as SAM3D and Fast SAM3D whose pose decoder may predict a different scale than that used by the evaluation data. 
We study the effect of pose optimization in \cref{figure: sam3d pose fit} and \cref{figure: trellis pose fit}.

For SAM3D and its variants, we maximize the intersection over union between the rendered input-view alpha mask and the given input alpha mask on the generated object.
We use ADAM optimizer for 200 iterations with a fixed learning rate of 0.03. 
As can be seen in \cref{figure: sam3d pose fit}, the post-generation pose optimization improves novel-view FID significantly. 
Thus in the paper, we report their evaluation results after post-generation pose optimization.
We do not include the pose optimization into the reported runtime in the paper.   

When evaluating TRELLIS and MDT-dist, we transform the evaluation cameras to
the object coordinate using the input camera poses in the evaluation set. 
In other words, the evaluation results utilize the input camera pose, which is privileged information that is typically not known during inference. 
As can be seen in \cref{figure: trellis pose fit}, the transformation improves both TRELLIS's and MDT-dist's evaluation results significantly. 
Thus, we report TRELLIS and MDT-dist results using the privileged information to reduce the effect of object pose mismatch. 

Note that we only apply post-generation pose optimization and adjustments to SAM3D (and its distilled variants), Fast-SAM3D, TRELLIS, and MDT-dist. 
FLiTo and LiTo do not use any post-generation pose optimization nor have access to any privileged information.

\paragraph{Additional ablation metrics.} 

Because certain artifacts frequently emerged during our ablations, we add three additional metrics to quantify their occurrence.
First, we observed that training can sometimes collapse and produce outputs that are flattened along the optical axis (see \Cref{figure:hps}). To measure this, we compute the ratio of the generated object extent along the x-axis (the optical axis in our setup) over the mean of the y-extent and z-extent, and then compute the absolute difference relative to the same number for ground truth objects --- this is denoted as ``dflat'' in our ablations. 

Second, we also observe that the generated latent can drift out of the original VAE encoder prior, which can degrade the performance of downstream decoders that are not utilized during training. An illustrative example is the point cloud, flow-matching-based decoder~\cite{chang20243d} of the LiTo representation (see \Cref{figure:kl}(c)). LiTo uses this decoder to supervise 3D geometry during tokenizer training --- however, to produce Gaussian splats during inference, they use an independently-trained occupancy decoder for efficiency. We similarly use this occupancy decoder for our decoded Gaussians in our training pipeline, and we do not use the point cloud decoder. Ideally, an occupancy grid inferred from the point cloud decoder should roughly match that of an occupancy decoder --- we quantify this by measuring the intersection-over-union of these occupancy outputs and calculating the absolute difference relative to the ground truth tokenizer IoU, denoted as ``dIoU'' in our experiments.

Finally, we find that generations can lose view-dependent appearance (see \Cref{figure:kl}(b)). To measure this, we calculate the strength of the 0th degree spherical harmonic for decoded Gaussians. Specifically, we calculate the energy of each degree for each Gaussian, and then average over all the Gaussians for a particular object weighted by opacity. We then calculate the ratio of 0th degree energy over total energy, and then average over all objects in the test set. We denote the absolute difference relative to the ground truth tokenizer average as ``dL0'' in our ablations.

\section{Runtime analysis}

We measure the runtime of individual methods on a single B200, a single H100, and a single M5 Max. 
All methods use the same inference settings used during evaluation (\cref{sec: eval details}).
To measure the runtime fairly, we measure the runtime of models after compilation when possible.\footnote{The exceptions are models whose compute graph is input-dependent, like the SLAT generator and the 3DGS of TRELLIS and SAM3D that depend on the number of occupied voxels.} 
We use SAM3D's compilation implementation, as well as SAM3D distillation variants and Fast-SAM3D. 
As TRELLIS and MDT-dist do not have official compilation implementation, we additionally implement compilation for these methods.  
We are also careful about the data types. 
SAM3D, Fast-SAM3D, TRELLIS, and MDT-dist use single-precision model weights and computation as their implementation intended. 
LiTo and FLiTo use PyTorch's autocast to bfloat16. 

As SAM3D, TRELLIS, MDT-dist rely on sparse convolution, we only measure the runtime of LiTo and FLiTo on M5 Max.
We use MLX with float16 for LiTo and FLiTo. 
No model weight quantization or compilation are used on M5 Max. 

The runtime analysis results are shown in \cref{table: runtime}.
As can be seen, from image to 3D latent, 1-step FLiTo only needs 67.5 ms on B200, 92.2 ms on H100, and 2.4 seconds on M5 Max. 
This is $\sim 70 \times$ speed improvement on all devices over LiTo.

\section{Additional experiments}

\begin{figure}[t]
\centering
\begingroup
\ifdefined\cellw\else\newlength{\cellw}\fi
\setlength{\cellw}{0.25\linewidth}
\begin{tabular}{cc|c}
\multicolumn{3}{c}{Input} \\
\multicolumn{3}{c}{\includegraphics[width=\cellw]{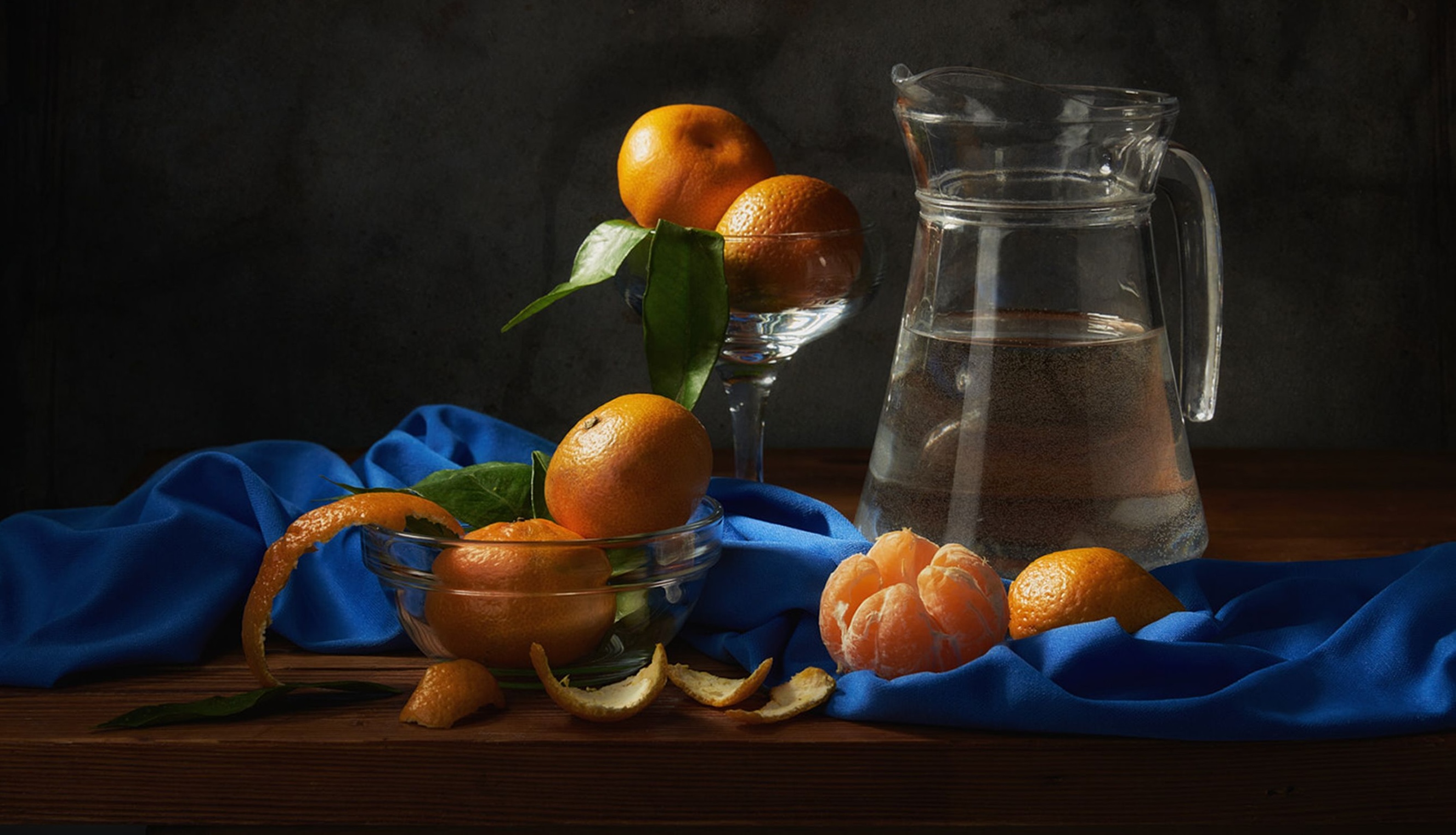}} \\
{\color{blue} Ours (1-step)} & {\color{blue}Ours (4-step)} & LiTo (20-step) \\
\includegraphics[width=\cellw]{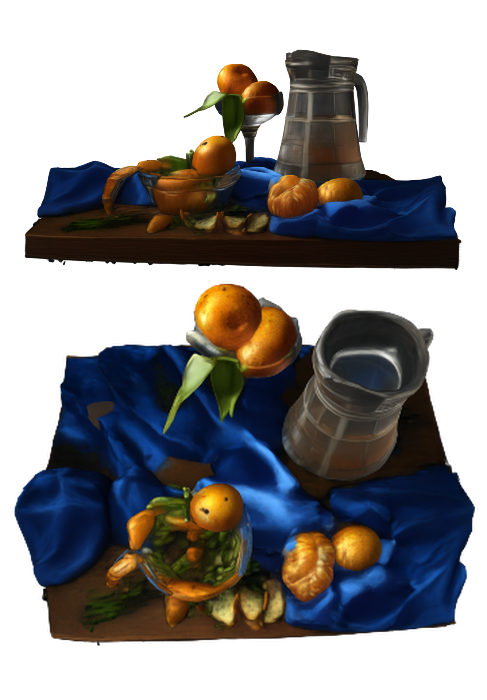} &
\includegraphics[width=\cellw]{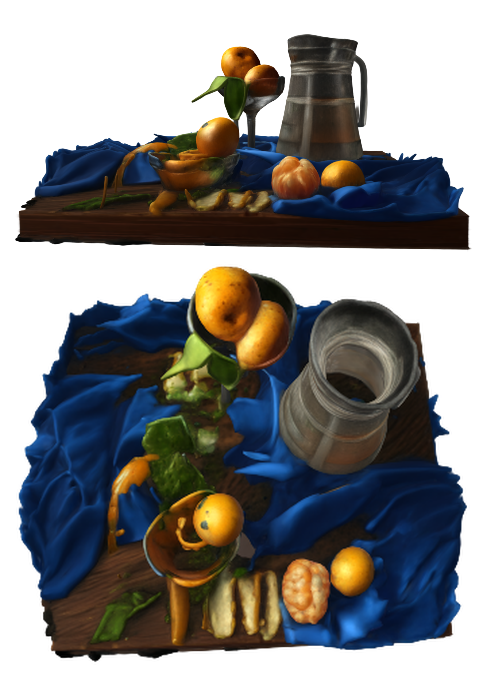} &
\includegraphics[width=\cellw]{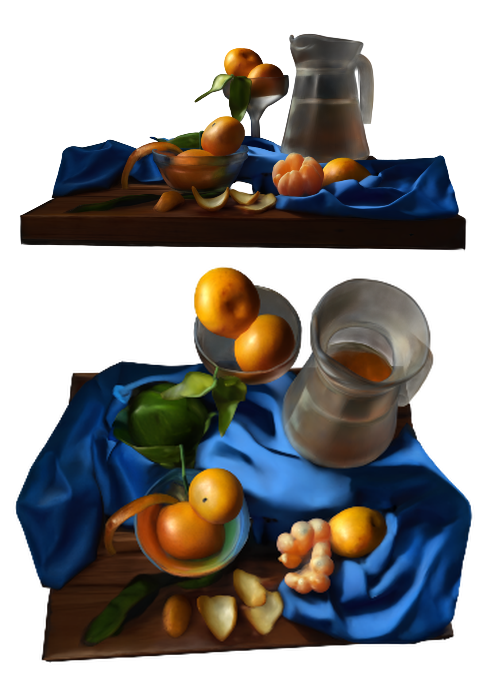} \\
SAM3D-Distill (1-step) & SAM3D-Distill (4-step) & SAM3D (20-step) \\
\includegraphics[width=\cellw]{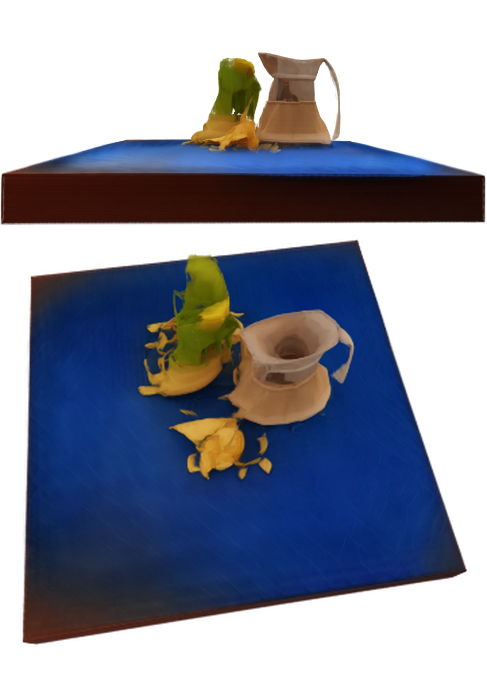} &
\includegraphics[width=\cellw]{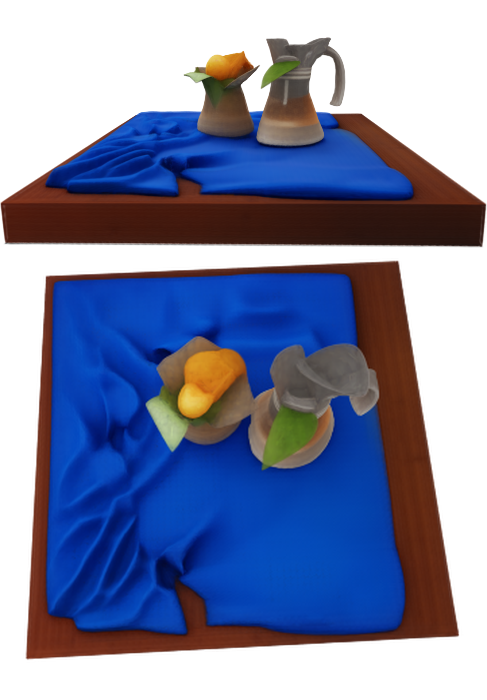} &
\includegraphics[width=\cellw]{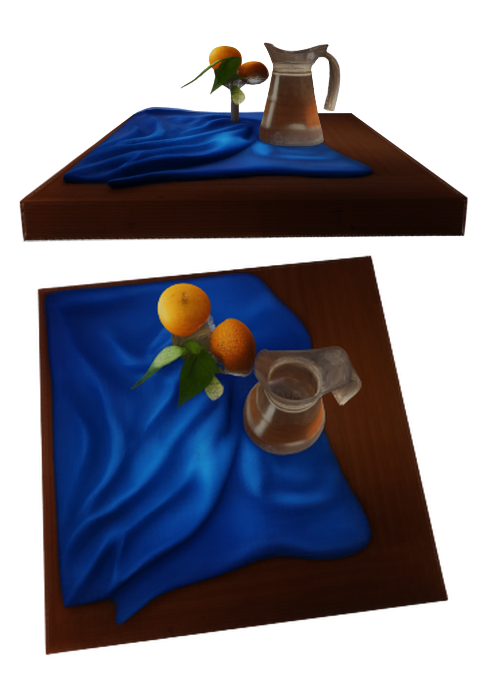} \\
MDT-dist (1-step) & MDT-dist (4-step) & TRELLIS (20-step) \\
\includegraphics[width=\cellw]{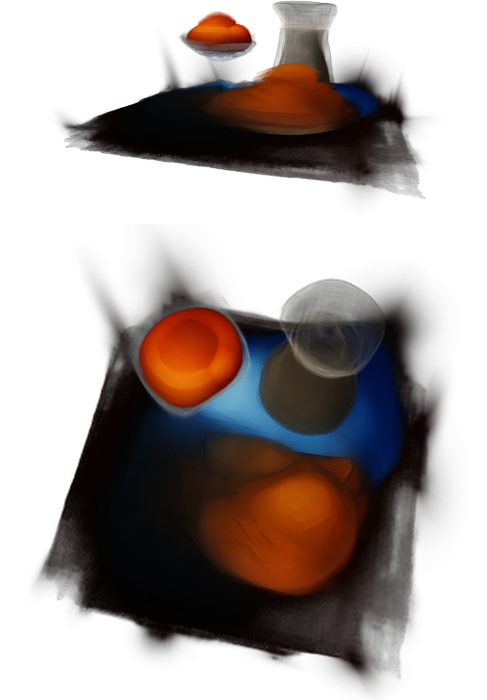} &
\includegraphics[width=\cellw]{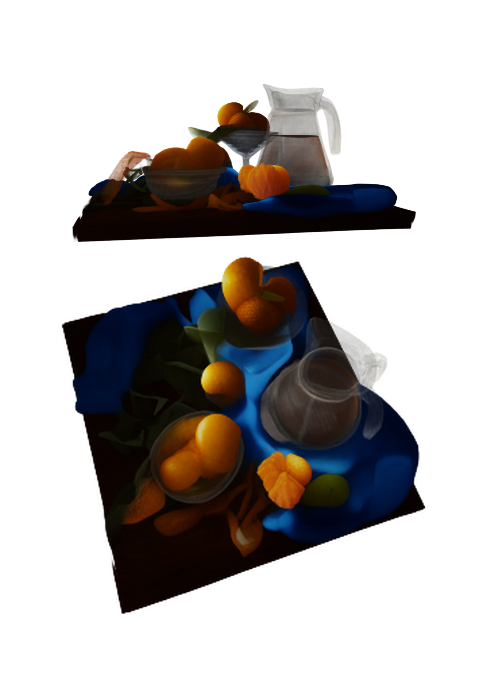} &
\includegraphics[width=\cellw]{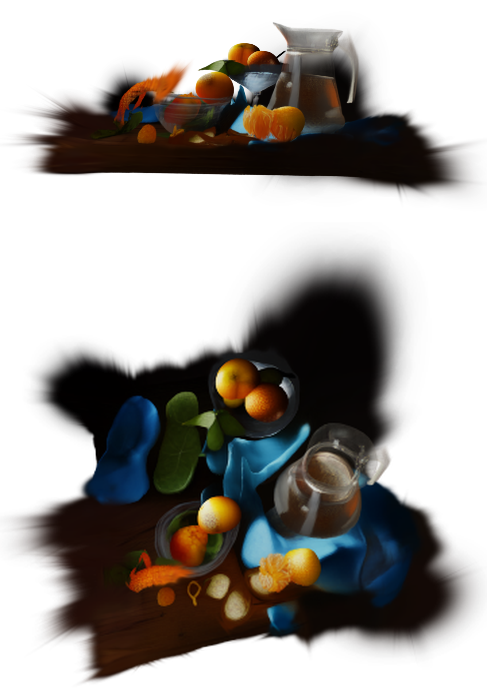} \\
\end{tabular}
\endgroup

\caption{\textbf{Qualitative step comparison, table scene.} Our approach is clearly able to capture the complexity of this still-life scene with just a few steps, while other approaches fail to produce plausible results. Image credit: \cite{still_life}}
\label{fig:qual_step_1}

\end{figure}

\begin{figure}

\centering
\begingroup
\ifdefined\cellw\else\newlength{\cellw}\fi
\setlength{\cellw}{0.26\linewidth}
\begin{tabular}{cc|c}
\multicolumn{3}{c}{Input} \\
\multicolumn{3}{c}{\includegraphics[width=0.5781\cellw]{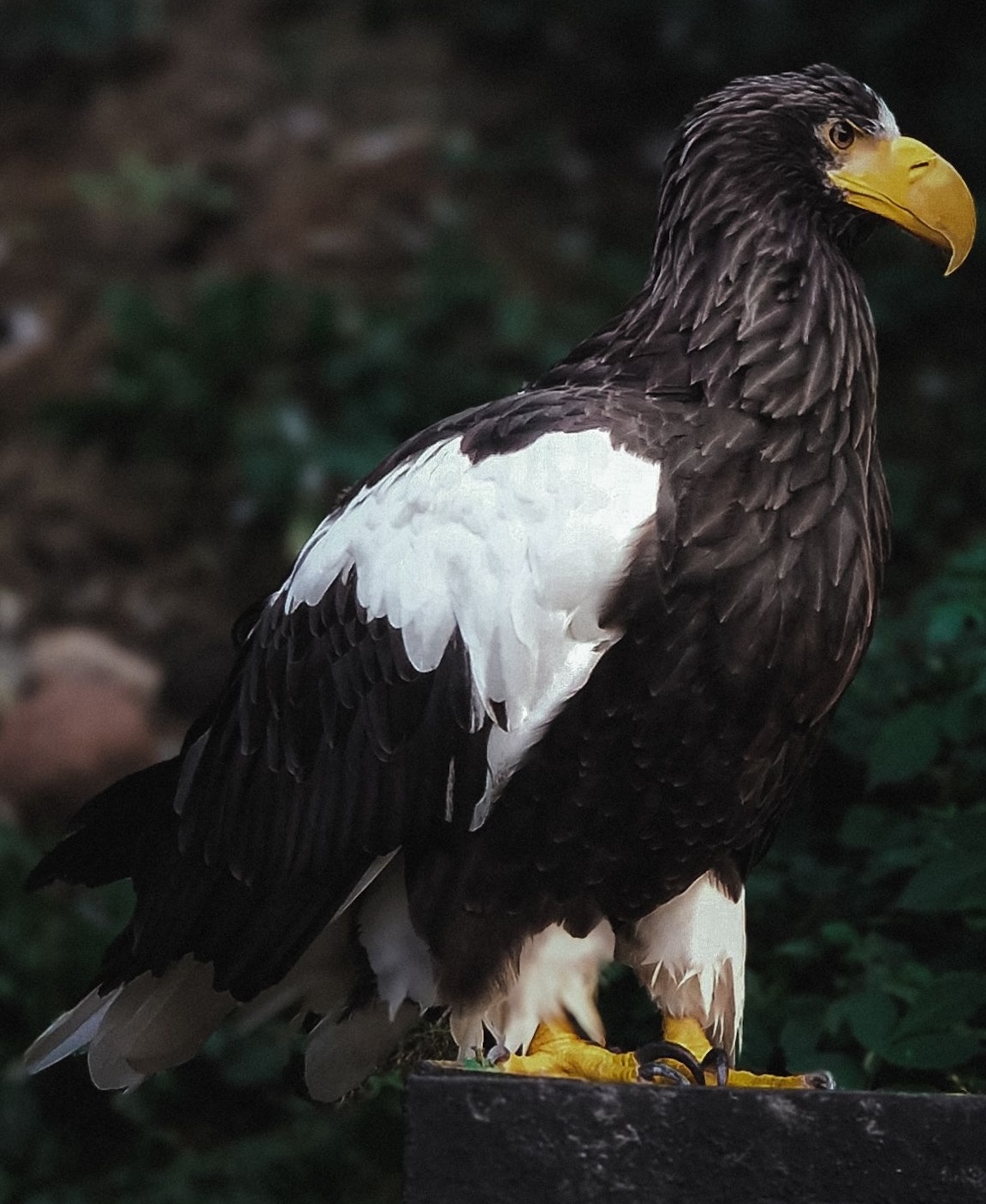}} \\
{\color{blue} Ours (1-step)} & {\color{blue}Ours (4-step)} & LiTo (20-step) \\
\includegraphics[width=\cellw]{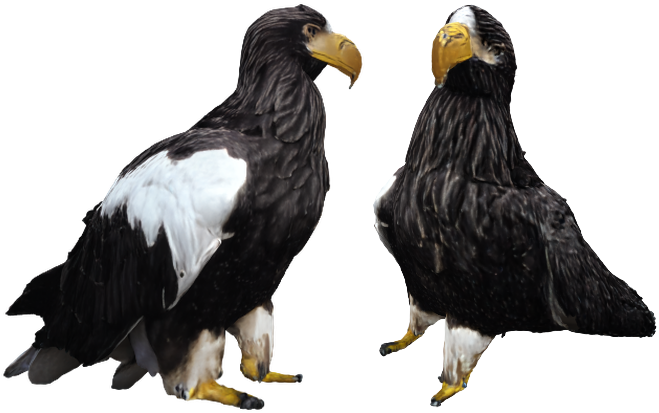} &
\includegraphics[width=\cellw]{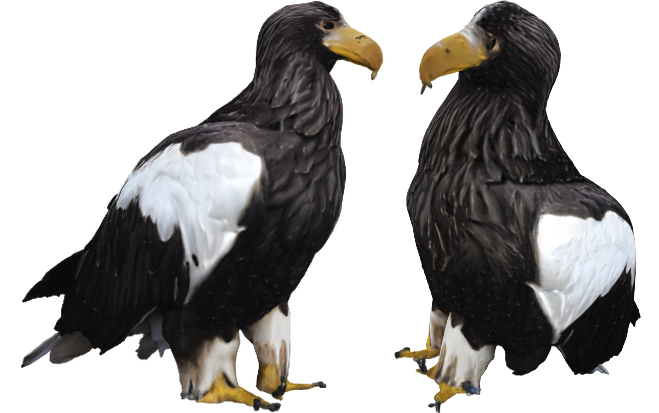} &
\includegraphics[width=\cellw]{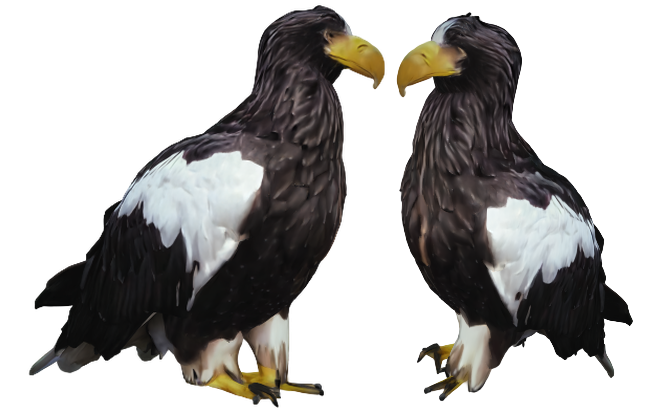} \\
SAM3D-Distill (1-step) & SAM3D-Distill (4-step) & SAM3D (20-step) \\
\includegraphics[width=\cellw]{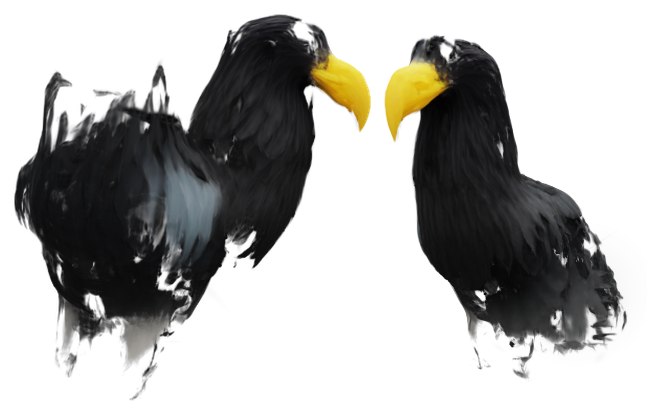} &
\includegraphics[width=\cellw]{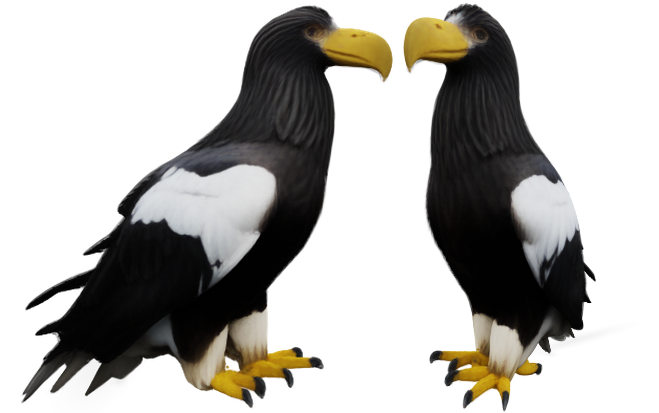} &
\includegraphics[width=\cellw]{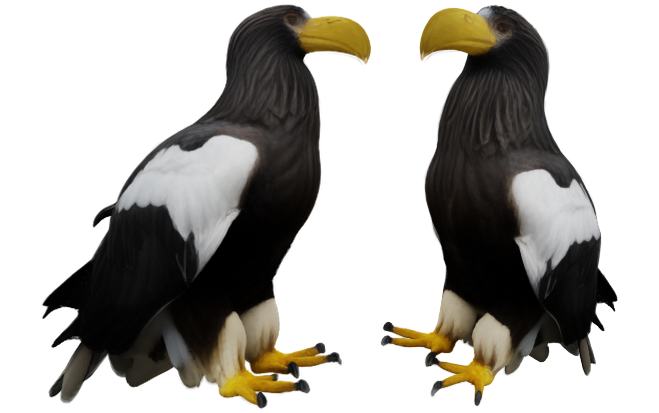} \\
MDT-dist (1-step) & MDT-dist (4-step) & TRELLIS (20-step) \\
\includegraphics[width=\cellw]{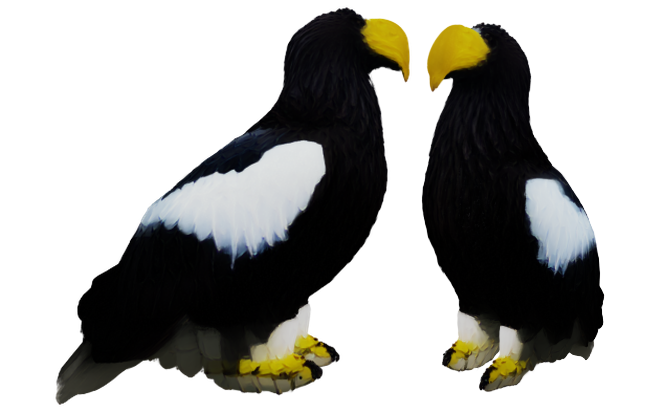} &
\includegraphics[width=\cellw]{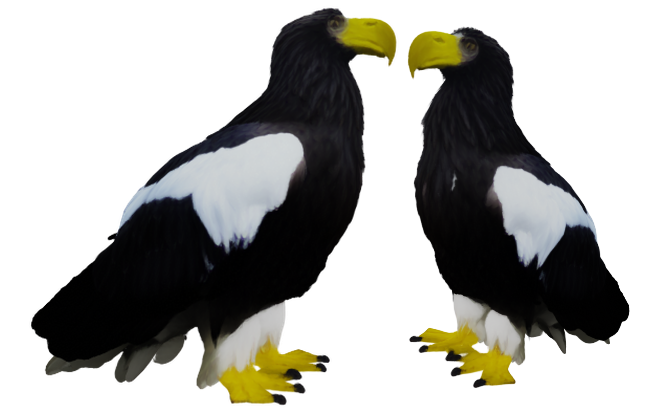} &
\includegraphics[width=\cellw]{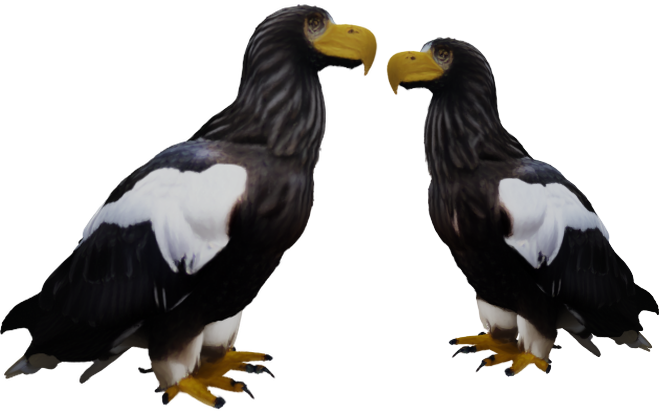} \\\\
\multicolumn{3}{c}{Input} \\
\multicolumn{3}{c}{\includegraphics[width=0.3824\cellw]{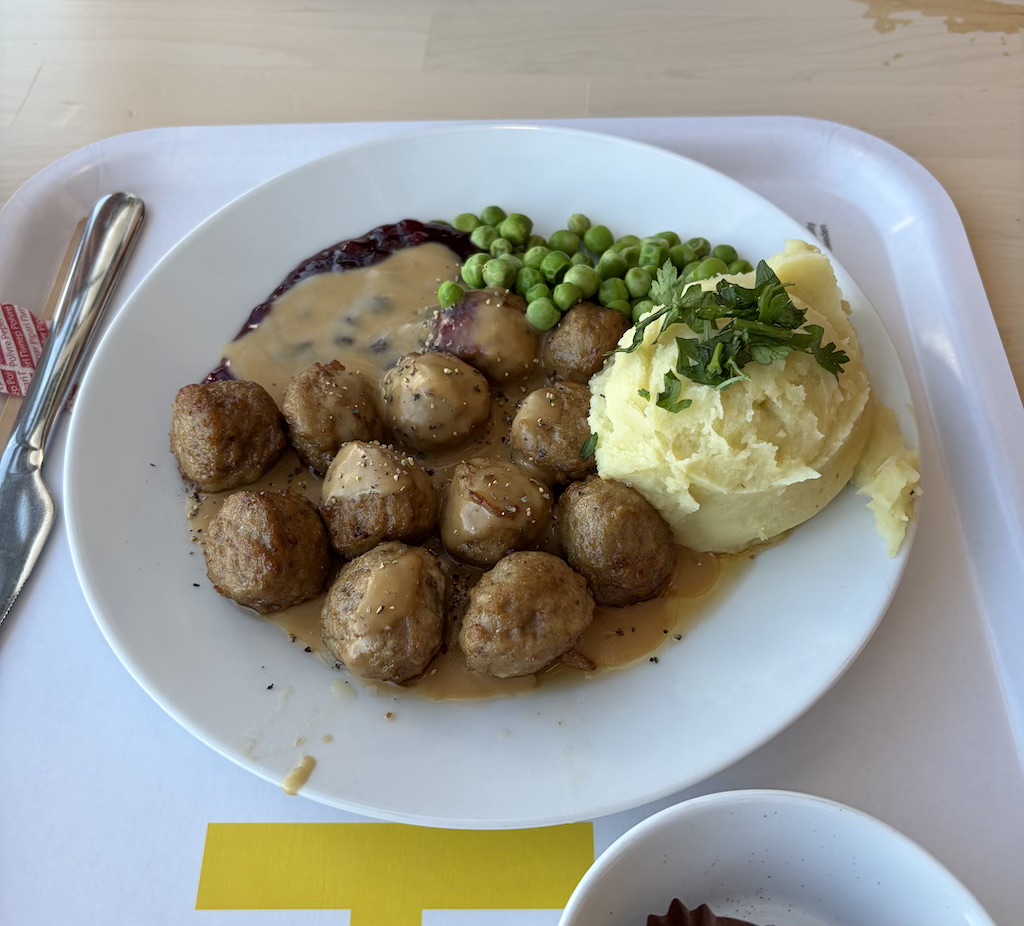}} \\
{\color{blue} Ours (1-step)} & {\color{blue}Ours (4-step)} & LiTo (20-step) \\
\includegraphics[width=\cellw]{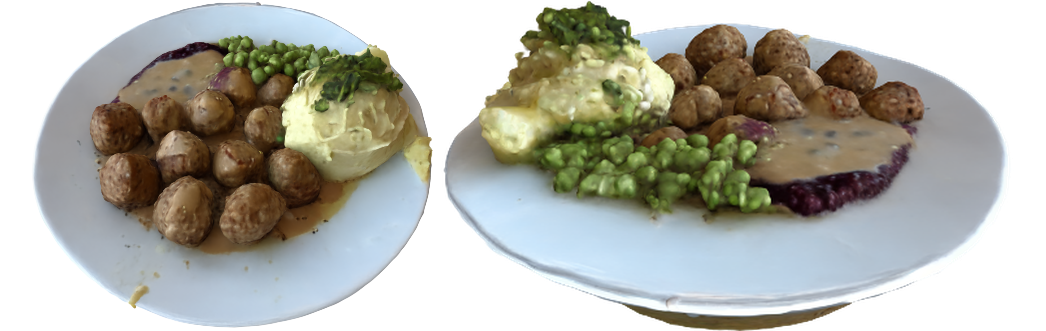} &
\includegraphics[width=\cellw]{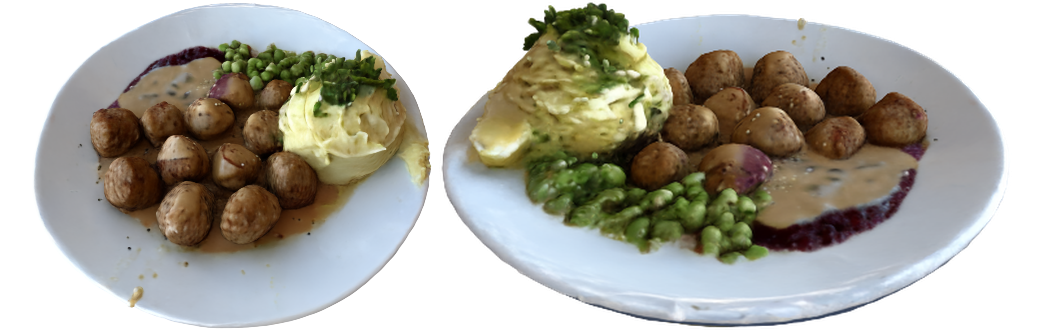} &
\includegraphics[width=\cellw]{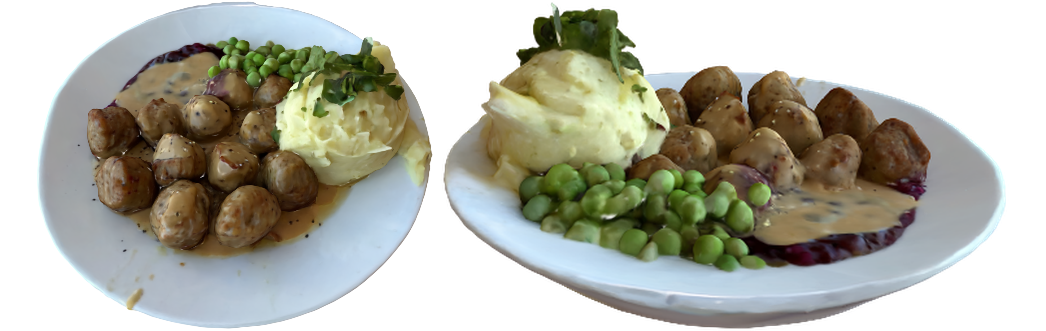} \\
SAM3D-Distill (1-step) & SAM3D-Distill (4-step) & SAM3D (20-step) \\
\includegraphics[width=\cellw]{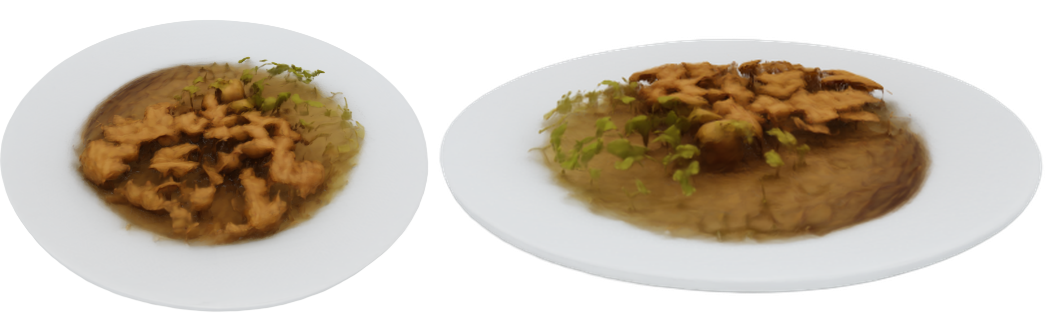} &
\includegraphics[width=\cellw]{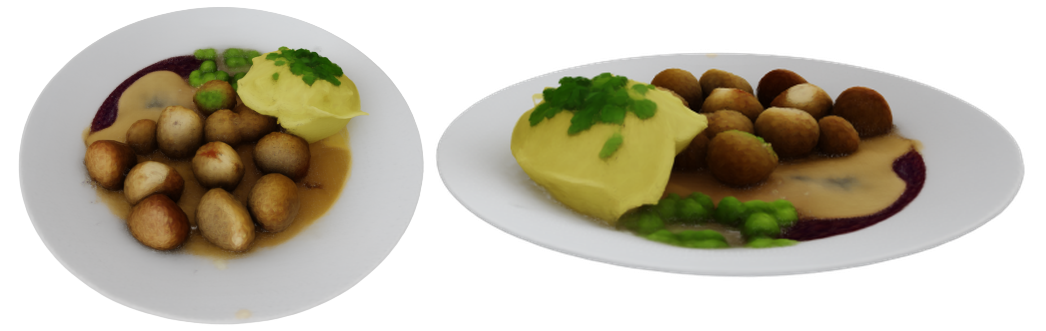} &
\includegraphics[width=\cellw]{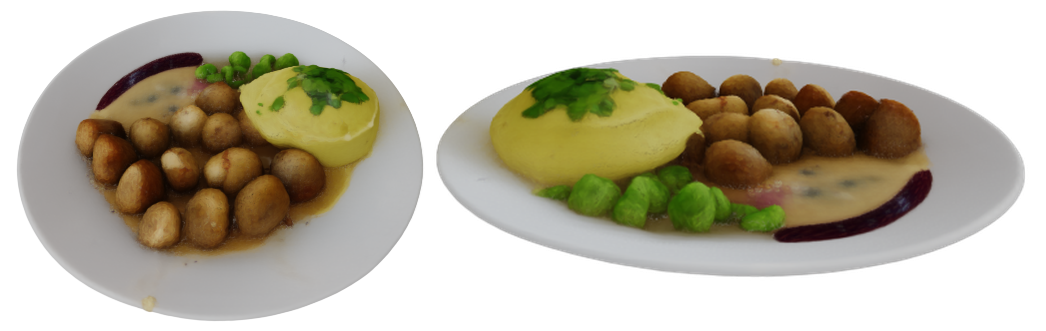} \\
MDT-dist (1-step) & MDT-dist (4-step) & TRELLIS (20-step) \\
\includegraphics[width=\cellw]{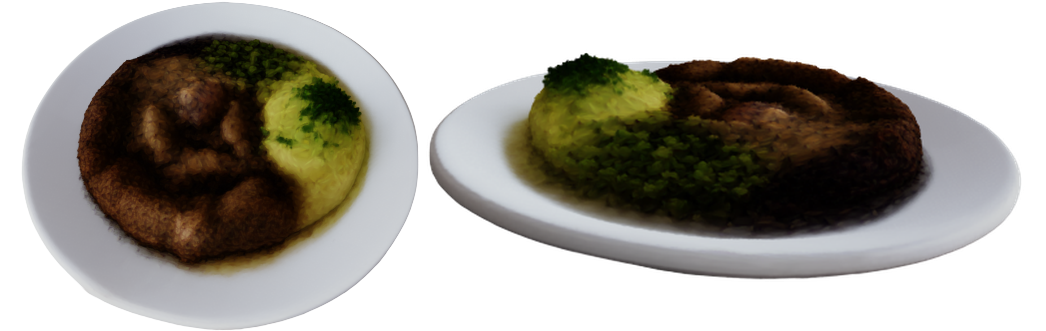} &
\includegraphics[width=\cellw]{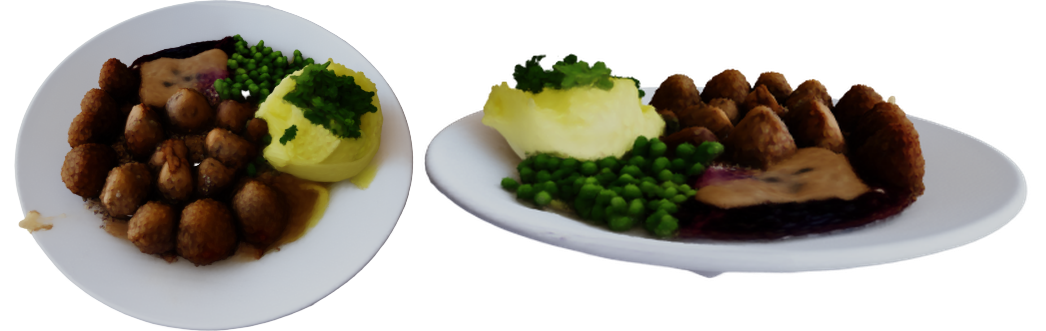} &
\includegraphics[width=\cellw]{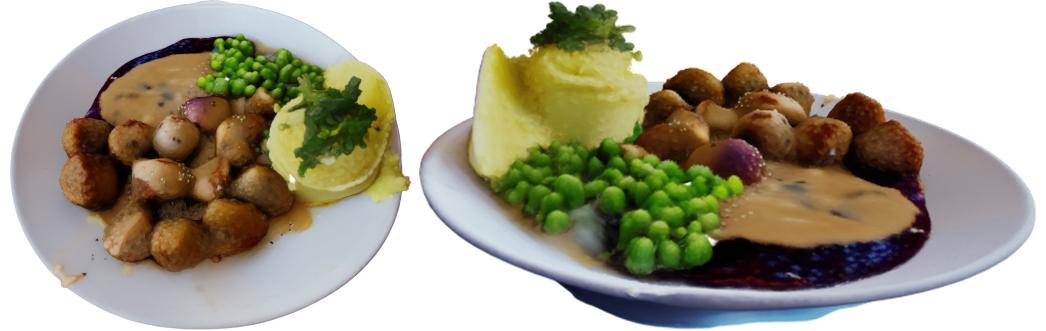} \\
\end{tabular}
\endgroup

\caption{\textbf{Qualitative step comparison, continued.} Our approach well reproduces the details in the input image with just a few steps. In contrast, SAM3D-Distill~\cite{chen2026sam} and MDT-dist~\cite{zhou2026few} fail to faithfully capture input content without significant visual distortion. Image credits: \cite{sea_eagle}}
\label{fig:qual_step_2}
\end{figure}

In \cref{fig:qual_step_1} and \cref{fig:qual_step_2}, we show qualitative results of our 1-step and 4-step model in relation to distillation baselines~\cite{chen2026sam,zhou2026few} as well as various many-step methods~\cite{chang2026lito,xiang2025structured,chen2026sam}. Our approach can be seen to match much of the detail and fine appearance that the base LiTo~\cite{chang2026lito} captures with just a few steps. In contrast, SAM3D-Distill~\cite{chen2026sam} and MDT-dist~\cite{zhou2026few} fail to capture much of the complexity.

\begin{figure}[t]                      
    \centering
    \begin{tabular}{c}
    \includegraphics[width=0.9\linewidth]{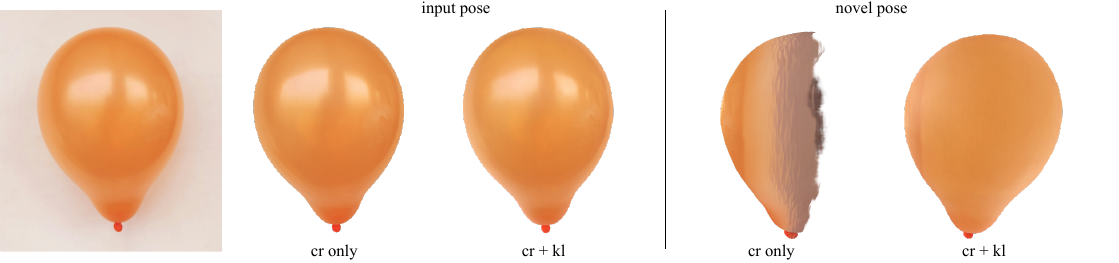}\\
    (a) Conditioning reconstruction supervision without KL results in backside collapse\\[1em]
    \includegraphics[width=0.9\linewidth]{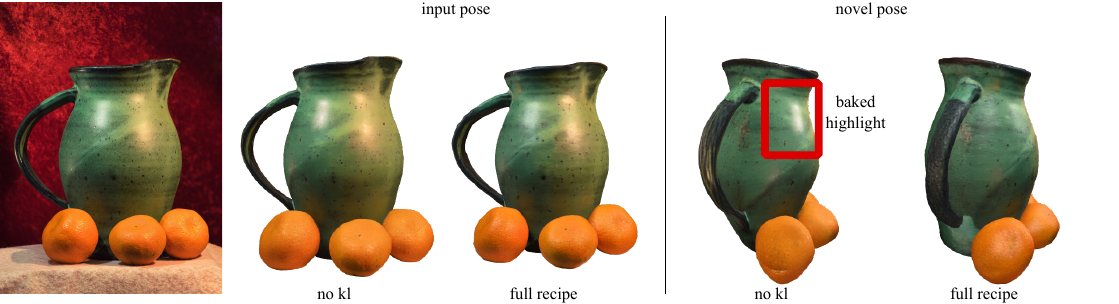}\\
    (b) Removing KL results in baked-in highlights\\[1em]
    \includegraphics[width=0.9\linewidth]{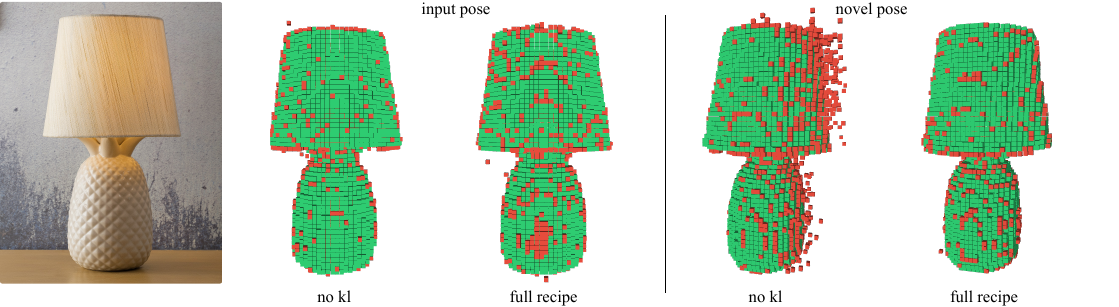}\\
    (c) Removing KL worsens performance of downstream decoders
    \end{tabular}
    \caption{The impact of KL divergence (qualitative). In \textbf{(a)}, finetuning the 1-step meanflow model using conditioning reconstruction loss alone without the KL term results in missing object backsides after just 10k iterations, as the model prioritizes the conditioning view. Such artifacts are resolved when the KL term is added during training.
    In \textbf{(b)}, removing KL from our full recipe results in baked-in highlights in output generations, reducing visual realism. In \textbf{(c)}, we compare occupancy grids computed from 1) the occupancy decoder used to produce Gaussians during our training and 2) the point cloud decoder used only during initial LiTo representation training. Green voxels indicate occupied voxels present in the occupancy grids from both decoders, and red voxels indicate voxels occupied only in the point cloud decoder output. Removing the KL minimization term can be seen to produce significant mismatch between the two decoders. Image credits: \cite{ballooncr,lamp,pitcher}}
    \label{figure:kl}
\end{figure}

\begin{figure}[t]                      
    \centering
    \begin{tabular}{c}
        \includegraphics[width=0.9\linewidth]{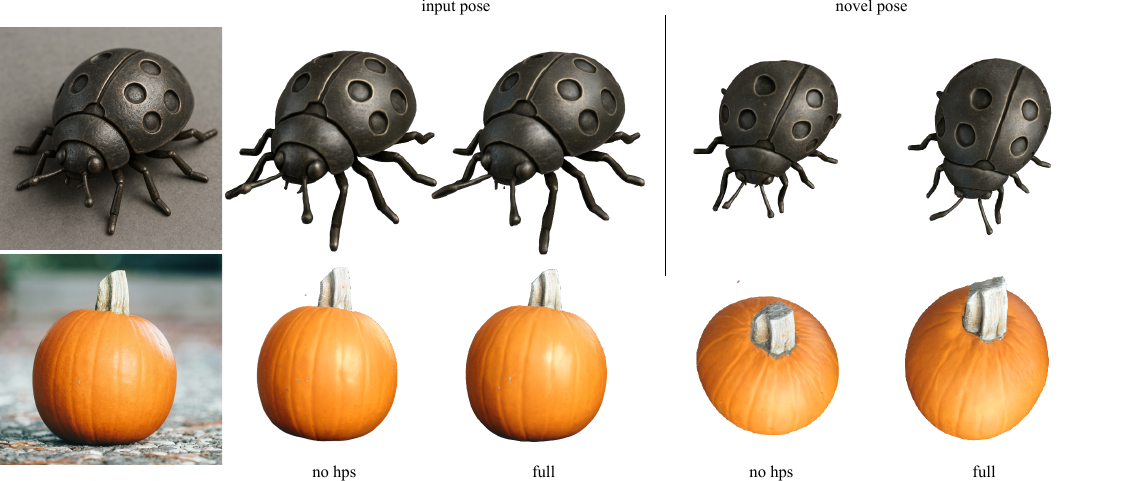}\\[1em]
    \end{tabular}
    \caption{Removing the HPS term induces slight flattening along the optical axis. Image credit: \cite{pumpkin}}
    \label{figure:hps}
\end{figure}

We also run an additional subtractive ablation in \Cref{tab:ablation-subtractive}. Dropping KL can be seen to improve all image metrics but substantively hurt latent and view dependence metrics. We provide qualitative visualizations of the downstream effects in \cref{figure:kl}.
HPSv3~\cite{ma2025hpsv3} can also be seen to be difficult to optimize well for most image-based metrics; however, removing it induces slight unnatural flattening in the output generations along the optical axis as shown in \cref{figure:hps}, which is an early indicator of collapse in our experiments. We thus opt to keep HPS supervision in the full recipe.

\begin{table*}[t]                      
    \centering
    \caption{Runtime measured on 50 objects in Objaverse, on B200, H100, and M5 Max.}
    \setlength{\tabcolsep}{3pt}
    \scriptsize
    \begin{adjustbox}{max width=\linewidth}
        \begin{tabular}{lrrrrr|r}
\toprule
Method & NFE for Gen & Pointmap (ms) & Sparse Struct Gen (ms) & Latent Gen (ms) & \textbf{Total Gen (ms)} & 3DGS Dec (ms) \\
\midrule
\multicolumn{7}{c}{\textbf{NVIDIA B200}} \\
\midrule
FLiTo (1 step, euler) & 1 & -- & -- & \phantom{0}\phantom{0}\phantom{0}\phantom{0}67.5\,$\pm$\,\phantom{0}\phantom{0}0.1 & \phantom{0}\phantom{0}\phantom{0}\phantom{0}67.5\,$\pm$\,\phantom{0}\phantom{0}0.1 & \phantom{0}80.3\,$\pm$\,\phantom{0}\phantom{0}3.7 \\
FLiTo (4 steps, euler) & 4 & -- & -- & \phantom{0}\phantom{0}\phantom{0}222.3\,$\pm$\,\phantom{0}\phantom{0}0.0 & \phantom{0}\phantom{0}\phantom{0}222.3\,$\pm$\,\phantom{0}\phantom{0}0.0 & \phantom{0}84.2\,$\pm$\,\phantom{0}\phantom{0}8.3 \\
MeanFlow LiTo (1 step, euler) & 1 & -- & -- & \phantom{0}\phantom{0}\phantom{0}\phantom{0}67.3\,$\pm$\,\phantom{0}\phantom{0}0.1 & \phantom{0}\phantom{0}\phantom{0}\phantom{0}67.3\,$\pm$\,\phantom{0}\phantom{0}0.1 & \phantom{0}77.9\,$\pm$\,\phantom{0}\phantom{0}2.9 \\
MeanFlow LiTo (4 steps, euler) & 4 & -- & -- & \phantom{0}\phantom{0}\phantom{0}249.0\,$\pm$\,\phantom{0}\phantom{0}0.1 & \phantom{0}\phantom{0}\phantom{0}249.0\,$\pm$\,\phantom{0}\phantom{0}0.1 & \phantom{0}77.8\,$\pm$\,\phantom{0}\phantom{0}2.0 \\
MDT-dist (1 step, euler, cfg) & 2 + 2 & -- & \phantom{0}\phantom{0}38.0\,$\pm$\,\phantom{0}0.9 & \phantom{0}\phantom{0}\phantom{0}112.2\,$\pm$\,\phantom{0}\phantom{0}9.5 & \phantom{0}\phantom{0}\phantom{0}150.3\,$\pm$\,\phantom{0}\phantom{0}9.4 & \phantom{0}16.7\,$\pm$\,\phantom{0}\phantom{0}5.2 \\
MDT-dist (4 steps, euler, cfg) & 7 + 7 & -- & \phantom{0}\phantom{0}99.7\,$\pm$\,\phantom{0}0.8 & \phantom{0}\phantom{0}\phantom{0}359.2\,$\pm$\,\phantom{0}52.2 & \phantom{0}\phantom{0}\phantom{0}458.9\,$\pm$\,\phantom{0}52.1 & \phantom{0}13.5\,$\pm$\,\phantom{0}\phantom{0}3.6 \\
SAM3D (ss distilled, 1 step, euler, cfg slat) & 1 + 2 & 55.1\,$\pm$\,0.2 & \phantom{0}\phantom{0}51.2\,$\pm$\,\phantom{0}3.2 & \phantom{0}\phantom{0}\phantom{0}206.0\,$\pm$\,\phantom{0}37.5 & \phantom{0}\phantom{0}\phantom{0}312.3\,$\pm$\,\phantom{0}37.4 & 157.5\,$\pm$\,151.9 \\
SAM3D (ss distilled, 4 steps, euler, cfg slat) & 4 + 8 & 55.1\,$\pm$\,0.2 & \phantom{0}136.6\,$\pm$\,\phantom{0}0.2 & \phantom{0}\phantom{0}\phantom{0}521.9\,$\pm$\,\phantom{0}71.7 & \phantom{0}\phantom{0}\phantom{0}713.6\,$\pm$\,\phantom{0}71.7 & 106.9\,$\pm$\,\phantom{0}74.9 \\
SAM3D (both distilled, 1 step, euler) & 1 + 1 & 55.2\,$\pm$\,0.2 & \phantom{0}\phantom{0}50.6\,$\pm$\,\phantom{0}0.2 & \phantom{0}\phantom{0}\phantom{0}139.5\,$\pm$\,\phantom{0}18.5 & \phantom{0}\phantom{0}\phantom{0}245.3\,$\pm$\,\phantom{0}18.5 & 150.3\,$\pm$\,125.1 \\
SAM3D (both distilled, 4 steps, euler) & 4 + 4 & 55.2\,$\pm$\,0.2 & \phantom{0}136.3\,$\pm$\,\phantom{0}0.2 & \phantom{0}\phantom{0}\phantom{0}329.6\,$\pm$\,\phantom{0}40.5 & \phantom{0}\phantom{0}\phantom{0}521.1\,$\pm$\,\phantom{0}40.5 & 107.3\,$\pm$\,\phantom{0}74.6 \\
SAM3D (25 steps, euler, cfg) & 75 + 50 & 55.2\,$\pm$\,0.2 & 1194.5\,$\pm$\,\phantom{0}0.7 & \phantom{0}\phantom{0}2575.1\,$\pm$\,502.7 & \phantom{0}\phantom{0}3824.8\,$\pm$\,502.7 & 118.9\,$\pm$\,101.1 \\
Fast-SAM3D (25 steps, euler, cfg) & 30 + 9.8 & 56.3\,$\pm$\,0.9 & 1130.1\,$\pm$\,13.2 & \phantom{0}\phantom{0}\phantom{0}646.7\,$\pm$\,\phantom{0}54.9 & \phantom{0}\phantom{0}1833.1\,$\pm$\,\phantom{0}58.7 & \phantom{0}37.2\,$\pm$\,\phantom{0}21.6 \\
TRELLIS (25 steps, euler, cfg) & 50 + 50 & -- & \phantom{0}558.9\,$\pm$\,\phantom{0}0.6 & \phantom{0}\phantom{0}2213.8\,$\pm$\,194.8 & \phantom{0}\phantom{0}2772.6\,$\pm$\,194.8 & \phantom{0}11.9\,$\pm$\,\phantom{0}\phantom{0}2.3 \\
LiTo (25 steps, heun, cfg) & 100 & -- & -- & \phantom{0}\phantom{0}4999.8\,$\pm$\,\phantom{0}\phantom{0}0.2 & \phantom{0}\phantom{0}4999.8\,$\pm$\,\phantom{0}\phantom{0}0.2 & \phantom{0}77.6\,$\pm$\,\phantom{0}\phantom{0}2.2 \\
\midrule
\multicolumn{7}{c}{\textbf{NVIDIA H100 80GB HBM3}} \\
\midrule
FLiTo (1 step, euler) & 1 & -- & -- & \phantom{0}\phantom{0}\phantom{0}\phantom{0}92.2\,$\pm$\,\phantom{0}\phantom{0}0.5 & \phantom{0}\phantom{0}\phantom{0}\phantom{0}92.2\,$\pm$\,\phantom{0}\phantom{0}0.5 & \phantom{0}84.1\,$\pm$\,\phantom{0}\phantom{0}3.1 \\
FLiTo (4 steps, euler) & 4 & -- & -- & \phantom{0}\phantom{0}\phantom{0}271.9\,$\pm$\,\phantom{0}\phantom{0}1.1 & \phantom{0}\phantom{0}\phantom{0}271.9\,$\pm$\,\phantom{0}\phantom{0}1.1 & \phantom{0}86.3\,$\pm$\,\phantom{0}\phantom{0}4.6 \\
MeanFlow LiTo (1 step, euler) & 1 & -- & -- & \phantom{0}\phantom{0}\phantom{0}\phantom{0}92.8\,$\pm$\,\phantom{0}\phantom{0}0.4 & \phantom{0}\phantom{0}\phantom{0}\phantom{0}92.8\,$\pm$\,\phantom{0}\phantom{0}0.4 & \phantom{0}83.5\,$\pm$\,\phantom{0}\phantom{0}1.7 \\
MeanFlow LiTo (4 steps, euler) & 4 & -- & -- & \phantom{0}\phantom{0}\phantom{0}342.5\,$\pm$\,\phantom{0}\phantom{0}1.2 & \phantom{0}\phantom{0}\phantom{0}342.5\,$\pm$\,\phantom{0}\phantom{0}1.2 & \phantom{0}82.6\,$\pm$\,\phantom{0}\phantom{0}1.7 \\
MDT-dist (1 step, euler, cfg) & 2 + 2 & -- & \phantom{0}\phantom{0}50.8\,$\pm$\,\phantom{0}1.3 & \phantom{0}\phantom{0}\phantom{0}154.7\,$\pm$\,\phantom{0}\phantom{0}9.5 & \phantom{0}\phantom{0}\phantom{0}205.5\,$\pm$\,\phantom{0}\phantom{0}9.6 & \phantom{0}20.6\,$\pm$\,\phantom{0}\phantom{0}5.5 \\
MDT-dist (4 steps, euler, cfg) & 7 + 7 & -- & \phantom{0}126.9\,$\pm$\,\phantom{0}1.0 & \phantom{0}\phantom{0}\phantom{0}523.4\,$\pm$\,\phantom{0}95.4 & \phantom{0}\phantom{0}\phantom{0}650.2\,$\pm$\,\phantom{0}95.5 & \phantom{0}18.2\,$\pm$\,\phantom{0}\phantom{0}4.9 \\
SAM3D (ss distilled, 1 step, euler, cfg slat) & 1 + 2 & 64.3\,$\pm$\,0.5 & \phantom{0}\phantom{0}66.9\,$\pm$\,\phantom{0}0.3 & \phantom{0}\phantom{0}\phantom{0}295.2\,$\pm$\,\phantom{0}\phantom{0}3.8 & \phantom{0}\phantom{0}\phantom{0}426.4\,$\pm$\,\phantom{0}\phantom{0}3.9 & \phantom{0}26.0\,$\pm$\,\phantom{0}\phantom{0}2.4 \\
SAM3D (ss distilled, 4 steps, euler, cfg slat) & 4 + 8 & 64.4\,$\pm$\,0.8 & \phantom{0}166.3\,$\pm$\,\phantom{0}0.5 & \phantom{0}\phantom{0}\phantom{0}787.8\,$\pm$\,\phantom{0}\phantom{0}9.8 & \phantom{0}\phantom{0}1018.6\,$\pm$\,\phantom{0}10.2 & \phantom{0}25.3\,$\pm$\,\phantom{0}\phantom{0}1.4 \\
SAM3D (both distilled, 1 step, euler) & 1 + 1 & 64.7\,$\pm$\,1.1 & \phantom{0}\phantom{0}67.2\,$\pm$\,\phantom{0}0.3 & \phantom{0}\phantom{0}\phantom{0}205.3\,$\pm$\,\phantom{0}\phantom{0}4.5 & \phantom{0}\phantom{0}\phantom{0}337.1\,$\pm$\,\phantom{0}\phantom{0}4.8 & \phantom{0}27.3\,$\pm$\,\phantom{0}\phantom{0}2.3 \\
SAM3D (both distilled, 4 steps, euler) & 4 + 4 & 64.7\,$\pm$\,1.2 & \phantom{0}166.2\,$\pm$\,\phantom{0}0.9 & \phantom{0}\phantom{0}\phantom{0}509.4\,$\pm$\,\phantom{0}\phantom{0}7.6 & \phantom{0}\phantom{0}\phantom{0}740.3\,$\pm$\,\phantom{0}\phantom{0}7.7 & \phantom{0}27.0\,$\pm$\,\phantom{0}\phantom{0}1.4 \\
SAM3D (25 steps, euler, cfg) & 75 + 50 & 64.7\,$\pm$\,1.1 & 1391.2\,$\pm$\,\phantom{0}1.5 & \phantom{0}\phantom{0}3989.9\,$\pm$\,\phantom{0}74.3 & \phantom{0}\phantom{0}5445.8\,$\pm$\,\phantom{0}73.8 & \phantom{0}27.0\,$\pm$\,\phantom{0}\phantom{0}1.9 \\
Fast-SAM3D (25 steps, euler, cfg) & 30 + 9.9 & 63.2\,$\pm$\,0.8 & 1779.5\,$\pm$\,17.1 & \phantom{0}\phantom{0}1028.4\,$\pm$\,\phantom{0}81.4 & \phantom{0}\phantom{0}2871.2\,$\pm$\,\phantom{0}85.5 & \phantom{0}29.6\,$\pm$\,\phantom{0}16.5 \\
TRELLIS (25 steps, euler, cfg) & 50 + 50 & -- & \phantom{0}696.0\,$\pm$\,\phantom{0}2.1 & \phantom{0}\phantom{0}3025.1\,$\pm$\,214.0 & \phantom{0}\phantom{0}3721.1\,$\pm$\,214.1 & \phantom{0}16.3\,$\pm$\,\phantom{0}\phantom{0}3.4 \\
LiTo (25 steps, heun, cfg) & 100 & -- & -- & \phantom{0}\phantom{0}6390.0\,$\pm$\,\phantom{0}\phantom{0}5.4 & \phantom{0}\phantom{0}6390.0\,$\pm$\,\phantom{0}\phantom{0}5.4 & \phantom{0}83.5\,$\pm$\,\phantom{0}\phantom{0}2.0 \\
\midrule
\multicolumn{7}{c}{\textbf{Apple M5 Max}} \\
\midrule
FLiTo (1 step, euler) & 1 & -- & -- & \phantom{0}\phantom{0}2351.7\,$\pm$\,\phantom{0}\phantom{0}5.7 & \phantom{0}\phantom{0}2351.7\,$\pm$\,\phantom{0}\phantom{0}5.7 & 884.4\,$\pm$\,249.9 \\
FLiTo (4 steps, euler) & 4 & -- & -- & \phantom{0}\phantom{0}7659.5\,$\pm$\,\phantom{0}85.7 & \phantom{0}\phantom{0}7659.5\,$\pm$\,\phantom{0}85.7 & 877.9\,$\pm$\,281.1 \\
LiTo (25 steps, heun, cfg) & 100 & -- & -- & 187246.8\,$\pm$\,\phantom{0}44.1 & 187246.8\,$\pm$\,\phantom{0}44.1 & 703.3\,$\pm$\,\phantom{0}94.4 \\
\bottomrule
\end{tabular}

    \end{adjustbox}
    \label{table: runtime}
\end{table*}

\begin{table*}[t]                      
    \centering
    \caption{Number of parameters of individual methods, separated by components.}
    \setlength{\tabcolsep}{3pt}
    \scriptsize
    \begin{adjustbox}{max width=\linewidth}
        \begin{tabular}{lrrrrr}
\toprule
Method & Image Encoder (M) & Depth Predictor (M) & Sparse Struct Gen (M) & Latent Gen (M) & Total Gen (M) \\
\midrule
FLiTo 1-step (MF init) & 305.2 & -- & -- & 727.0 & 727.0 \\
FLiTo 4-step (DMD init) & 305.2 & -- & -- & 626.7 & 626.7 \\
FLiTo 4-step (MF init) & 305.2 & -- & -- & 727.0 & 727.0 \\
LiTo  & 305.2 & -- & -- & 626.7 & 626.7 \\
SAM3D & 344.8 & 316.8 & 960.0 & 600.4 & 1560.4 \\
Fast-SAM3D & 344.8 & 316.8 & 960.0 & 600.4 & 1560.4 \\
MDT-dist & 304.4 & -- & 555.5 & 600.4 & 1156.0 \\
TRELLIS & 304.4 & -- & 555.5 & 600.4 & 1156.0 \\
\bottomrule
\end{tabular}

    \end{adjustbox}
    \label{table: param}
\end{table*}

\begin{table}[htbp]
\caption{Small-scale subtractive ablation of different losses in a 1-step setting. Arrows give the direction of improvement. ``cr" is short for ``conditioning reconstruction loss". ``clip", ``fd" and ``hps" refer to our proposed semantic consistency, feature-distribution matching and human-preference supervision rewards, respectively.}
\label{tab:ablation-subtractive}
\centering
\begin{adjustbox}{max width=\linewidth}
\begin{tabular}{lrrrrrrrrrrrrr}
\toprule
& \multicolumn{2}{c}{input view} & \multicolumn{2}{c}{novel view} & \multicolumn{2}{c}{preference} & \multicolumn{2}{c}{alignment} & \multicolumn{2}{c}{geometry} & \multicolumn{2}{c}{latent} & view-dep\\
\cmidrule(lr){2-3}
\cmidrule(lr){4-5}
\cmidrule(lr){6-7}
\cmidrule(lr){8-9}
\cmidrule(lr){10-11}
\cmidrule(lr){12-13}
\cmidrule(lr){14-14}
method & fid$\downarrow$ & lpips$\downarrow$ & fid$\downarrow$ & kid$\downarrow$ & pick$\uparrow$ & hps$\uparrow$ & siglip$\uparrow$ & clip$\uparrow$ & uni3D$\uparrow$ & dflat$\downarrow$ & nll$\downarrow$ & dIoU$\downarrow$ & dL0$\downarrow$\\
\toprule
full & 31.71 & 11.83 & 16.38 & 3.25 & 19.60 & 3.336 & 0.878 & 0.896 & 0.364 & 0.015 & -0.704 & 0.006 & 0.031\\
$-$ kl & 30.5 & 11.48 & 14.6 & 2.4 & 19.67 & 3.860 & 0.880 & 0.901 & 0.367 & 0.164 & -0.106 & 0.206 & 0.057\\
$-$ fd & 33.0 & 11.52 & 19.1 & 4.4 & 19.59 & 3.145 & 0.876 & 0.895 & 0.363 & 0.197 & -0.688 & 0.012 & 0.031\\
$-$ hps & 31.0 & 11.53 & 16.1 & 3.1 & 19.62 & 3.431 & 0.880 & 0.899 & 0.363 & 0.176 & -0.728 & 0.009 & 0.022\\
$-$ clip & 30.2 & 11.44 & 20.3 & 5.2 & 19.64 & 3.047 & 0.869 & 0.893 & 0.355 & 0.385 & -0.756 & 0.003 & 0.025\\
$-$ cr & 37.1 & 12.68 & 18.5 & 4.0 & 19.58 & 3.134 & 0.874 & 0.893 & 0.363 & 0.058 & -0.667 & 0.004 & 0.023\\
\bottomrule
\end{tabular}
\end{adjustbox}
\end{table}

\end{document}